\pdfoutput=1
\documentclass[conference]{IEEEtran}
\IEEEoverridecommandlockouts

\usepackage{cite}
\usepackage{amsmath}
\usepackage{amssymb}
\usepackage{graphicx}
\usepackage[hyphens]{url}
\usepackage{booktabs, adjustbox}
\usepackage{xcolor}

\definecolor{linkblue}{rgb}{0.21,0.49,0.74}
\usepackage[colorlinks, allcolors=linkblue]{hyperref}
\hypersetup{pdftitle={UniBody: One Decoder Is Enough for Label-Free Acceleration of SAM 3D Body}, pdfauthor={Dara Varam, Taraneh Aminosharieh Najafi, David Atienza}}

\usepackage[capitalize]{cleveref}
\crefname{section}{Sec.}{Secs.}
\Crefname{section}{Section}{Sections}
\Crefname{table}{Table}{Tables}
\crefname{table}{Tab.}{Tabs.}
\crefname{appendix}{Appendix}{Appendices}
\Crefname{appendix}{Appendix}{Appendices}

\newif\ifpreprint
\preprinttrue
\newcommand{\suppref}[1]{\ifpreprint\cref{#1}\else the supplementary material\fi}
\newcommand{\seesupp}[1]{\ifpreprint\cref{#1}\else see the supplementary material\fi}
\newcommand{\supponly}[1]{\ifpreprint#1\fi}

\newcommand{\ours}{UniBody}

\newcommand{\weblink}[2]{\href{#1}{#2}}

\title{UniBody: One Decoder Is Enough for Label-Free Acceleration of SAM 3D Body}
\makeatletter\let\thetitle\@title\makeatother

\author{
    \IEEEauthorblockN{Dara Varam, Taraneh Aminosharieh Najafi, David Atienza}
    \IEEEauthorblockA{Embedded Systems Laboratory, \'Ecole Polytechnique F\'ed\'erale de Lausanne\\
    Lausanne, Switzerland\\
    \{dara.varam, taraneh.aminoshariehnajafi, david.atienza\}@epfl.ch\\[2pt]
    \weblink{https://daravaram.github.io/unibody}{\raisebox{-0.12em}{\includegraphics[height=0.85em]{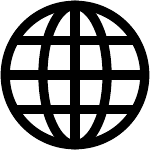}}~DaraVaram/UniBody} \quad \weblink{https://huggingface.co/DaraV/UniBody}{\raisebox{-0.2em}{\includegraphics[height=1.05em]{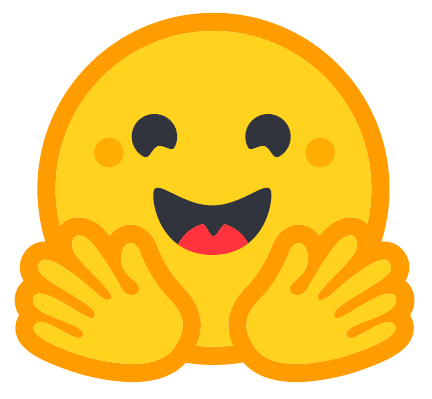}}~DaraV/UniBody}}
}

\begin{document}
\bstctlcite{IEEEexample:BSTcontrol}

\maketitle

\begin{figure*}[t]
    \centering
    \includegraphics[width=\linewidth]{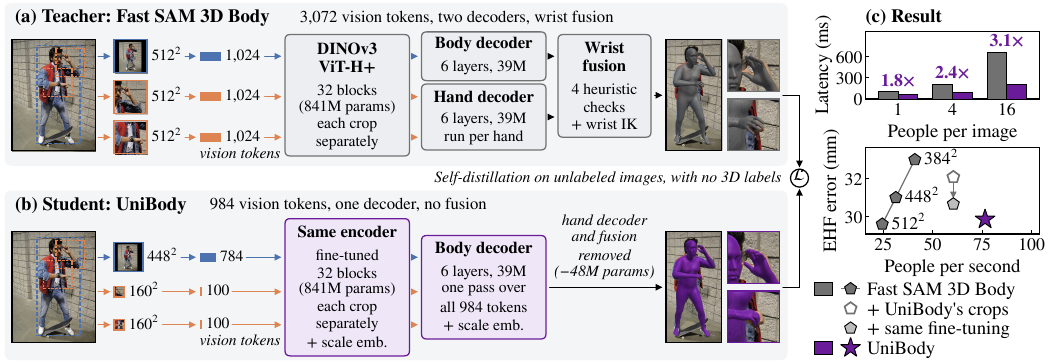}
    \caption{\textbf{(a)} Fast SAM~3D~Body encodes a $512^2$ body crop and two $512^2$ hand crops (3,072 tokens), running separate decoders for the body and hands and merging their outputs with a heuristic wrist-fusion step. \textbf{(b)} Our model encodes a $448^2$ body crop and two $160^2$ hand crops (984 tokens). We keep only the body decoder to predict the whole body, including the hands, training through self-distillation from \textbf{(a)} on unlabeled images. \textbf{(c)} On an A100, UniBody is $1.8\times$ faster than Fast SAM~3D~Body for one person and $3.1\times$ for 16 (top). At about the same error on the EHF dataset, it reaches a higher throughput for 16 people per image than the pipeline at any crop size, and than the two-decoder pipeline given UniBody's crops, before or after the same fine-tuning (bottom).}
    \label{fig:System-Diagram}
\end{figure*}

\begin{abstract}
    Whole-body 3D human mesh recovery pipelines such as SAM~3D~Body have set a strong standard for accurate 3D reconstruction from a single image. Their accelerated successors have aimed at speeding up this reconstruction without sacrificing accuracy. However, they remain architecturally bottlenecked: by decoupling body and hand estimation, these methods encode two high-resolution hand crops per person, decode them separately, and then combine their outputs through heuristic functions. This per-person branching limits not only the throughput, but also the scaling to multi-person scenes. We present UniBody, a unified, single-decoder design that discards the separate hand decoder and heuristic fusion, feeding tokens from one body crop and two low-resolution hand crops directly into the body decoder. UniBody is distilled from Fast SAM~3D~Body on unlabeled images and reads around a third of the vision tokens, while outperforming or matching its teacher within a small pre-defined margin on all metrics and benchmarks. We demonstrate that single-decoder unification enables aggressive token reductions: UniBody runs $1.8\times$ faster than Fast SAM~3D~Body for one person and $3.1\times$ for 16 ($8.9\times$ and $7.5\times$ faster than SAM~3D~Body). It also needs $2.3\times$ less GPU energy per frame than its teacher for one person and $3.3\times$ for 16, exceeding the corresponding speedups, and it processes four people for about the energy that its teacher spends on one. No baseline we evaluate is both more energy-efficient and more accurate.
\end{abstract}

\section{Introduction}
\label{sec:intro}

Given a single, unconstrained image, SAM~3D~Body~\cite{yang2026sam} is able to recover a whole-body 3D human mesh with exceptional accuracy. With nearly a billion parameters, however, it incurs substantial computational and energy overhead, which scales linearly with the number of people within a scene or frame. For every detected person, the pipeline encodes three crops (the body and each hand), runs two independent decoders, and reconciles their outputs via heuristic wrist-fusion rules. As a consequence, multi-person frames suffer from severe throughput bottlenecks. 

Fast SAM~3D~Body~\cite{yang2026fast} streamlines execution to reach near-interactive frame rates without any retraining, and concurrent work distills SAM~3D~Body's encoder into smaller ones for the body~\cite{cao2026FAB} or the hands~\cite{cao2026FAH} alone. These methods, however, keep the original two-branch division: one branch processes the body, and a second processes the hands. We challenge the architectural necessity of this decoupled design. If the body decoder could be exposed to the hands directly through multi-scale visual tokens, a second decoder and an arbitration rule would become functionally redundant.

To this end, we introduce \textbf{UniBody}, a single-decoder reformulation of SAM~3D~Body. UniBody encodes a compact body crop alongside two low-resolution hand crops, feeding the concatenated token sequence directly into the existing body decoder. Rather than training from scratch, UniBody is initialized and distilled from Fast SAM~3D~Body on unlabeled images in roughly 14 GPU-hours. This training process requires no 3D ground-truth labels or manual annotations, relying only on the person boxes and wrist keypoints from the pipeline's own pose detector. The same method holds on both released checkpoints of SAM~3D~Body. 

As shown in~\cref{fig:System-Diagram}, by processing less than a third of the vision tokens, UniBody matches Fast SAM~3D~Body within a small pre-defined margin across every evaluation metric on five benchmarks, while also being considerably faster and more energy-efficient (\cref{fig:main-energy-person,fig:main-energy-frame}).

We summarize our contributions as follows: 
\begin{enumerate}
    \item We demonstrate that the dedicated hand decoder and heuristic fusion rules in SAM~3D~Body are redundant: a single unified decoder attending jointly to body and hand tokens matches two-decoder performance.
    \item We present \textbf{UniBody}, a label-free distillation of Fast SAM~3D~Body that reads $3\times$ fewer vision tokens and runs $1.8\times$ faster than Fast SAM~3D~Body for one person and $3.1\times$ for 16 ($8.9\times$ and $7.5\times$ against SAM~3D~Body). Measured on three GPUs, its energy savings over its teacher match or exceed its speedups ($2.3\times$ and $3.3\times$ less GPU energy per frame on an A100), and no evaluated baseline is both more energy-efficient and more accurate.
    \item We isolate the role of the architectural unification through controlled ablations, showing that a two-decoder control trained with identical compact inputs and distillation budgets degrades in accuracy while UniBody does not. This confirms that joint body--hand decoding makes aggressive hand-token compression feasible. 
\end{enumerate}

\section{Related Work}
\label{sec:related}

\paragraph{Whole-body mesh recovery} Because hands occupy few pixels in full-body crops, whole-body pipelines typically isolate them. Multi-crop methods (ExPose~\cite{choutas2020monocular}, PIXIE~\cite{feng2021collaborative}, PyMAF-X~\cite{zhang2023pymaf}) encode high-resolution part crops separately and merge their outputs in a separate fusion step, whereas feature-cropping approaches (OSX~\cite{lin2023one}, SMPLer-X~\cite{cai2023smpler}) pool part features from a shared encoder for dedicated part decoders or heads. One-stage models (AiOS~\cite{sun2024aios}, Multi-HMR~\cite{baradel2024multi}) omit part crops entirely at the cost of hand accuracy. SAM~3D~Body~\cite{yang2026sam} adopts the multi-crop paradigm, pairing separate body and hand decoders with rule-based fusion; the concurrent video model CADENCE~\cite{peart2026cadence} similarly re-encodes hand crops through a separate hand pathway, whose output replaces the body estimate's finger rotations by a fixed rule. UniBody retains multi-crop inputs for spatial detail but removes the hand decoder and fusion heuristics, feeding hand tokens directly to the body decoder.

\paragraph{Accelerating SAM~3D~Body} Fast SAM~3D~Body~\cite{yang2026fast} speeds up inference without retraining by sourcing hand boxes from a pose detector, batching crops, pruning the second decoder pass, and compiling the graph. However, it retains both decoders and fusion rules. Two concurrent works distill SAM~3D~Body's encoder into smaller ones, for the body alone (FAB~\cite{cao2026FAB}) or the hands alone (FAH~\cite{cao2026FAH}). UniBody is orthogonal to both: it keeps the encoder and removes the hand decoder and the fusion from the whole-body model, so a distilled encoder could run underneath it. Finally, InstantHMR~\cite{adjel2026instanthmr} trains CNN-based mobile regressors on SAM~3D~Body's released annotations, trading substantial accuracy for ultra-low latency.

\paragraph{Token reduction and self-distillation} Vision transformer latency scales with token count, motivating internal token merging/pruning~\cite{bolya2022token,mehraban2026fasthmr,kinfu2023efficient} or lower input resolutions~\cite{touvron2019fixing,wang2020resolution}. Mixed-resolution inputs allocate higher token density to salient regions~\cite{su2025sat,schmidt2025segment}. UniBody achieves this without extra routing modules by reusing the teacher's existing body and hand crops. Finally, following standard label-free distillation~\cite{radosavovic2018data,hinton2015distilling}, we initialize the single-decoder student from teacher weights and fine-tune briefly on unlabeled images.

\section{Methodology}
\label{sec:method}

\subsection{What SAM~3D~Body computes}
SAM~3D~Body recovers the whole-body mesh in the Momentum Human Rig (MHR) parameterization~\cite{MHR:2025}. Fast SAM~3D~Body (UniBody's teacher model) keeps the same model and parameterization while reducing the inference cost. For every person, it does the following: \textbf{(1)} Three square crops are made, one around the whole person and one around each wrist found by the pipeline's pose detector, all at $512\times512$ pixels. Each crop is encoded by the same Vision Transformer (ViT)~\cite{dosovitskiy2020image}, which is either a DINOv3~\cite{simeoni2025dinov3} ViT-H+ backbone or a ViT-H, depending on the released checkpoint. \textbf{(2)} A body decoder reads the body crop's vision tokens and predicts the full body (including the hands), and a separate hand decoder with the same architecture reads each hand crop. \textbf{(3)} A hand-written, heuristic-based fusion rule then decides whether to keep the body decoder's estimate of the hands, or to graft the hand decoder's estimate onto the arm by inverse kinematics (IK) at the wrists. This is shown in Fig.~\ref{fig:System-Diagram}\textbf{(a)}. 

Over 90\% of the computation is in the encoder, and it grows with the number of tokens: since each person costs three full $512\times512$ crops, the encoder dominates the run time of a crowded image. For a single person, much of the run time is instead spent in the decoders, whose many small sequential operations cost about the same regardless of the number of tokens; the pipeline runs two of them, plus the fusion.

\subsection{UniBody}

As seen in Fig.~\ref{fig:System-Diagram}\textbf{(b)}, UniBody keeps the same encoder and body decoder, but drops the hand decoder and the wrist fusion step. We consider the same three regions: the full body and each hand separately. However, the resolution is scaled down. Instead of three $512\times512$ crops, the full body is given a resolution of $448\times448$, and each hand is given a resolution of $160\times160$. The resulting number of vision tokens consequently drops from 3,072 to 984. We cut all crops with area averaging when a crop shrinks the image, rather than the pipeline's plain bilinear warp. We compare the two in \suppref{tab:why,tab:supp:ablations}.

As in the teacher, each crop is encoded separately (the two hand crops in one batched call), and the body decoder attends to the tokens of all three crops. Its queries already include the hands, so nothing in it needs changing. The only new parameters are two learned scale embeddings per region: one added to that region's tokens before the encoder, and another before the decoder (initialized to 0, about 8\,k weights in total). At initialization, UniBody is thus exactly the teacher's encoder and body decoder, applied to the new crops.

The alternative release of SAM~3D~Body uses a ViT-H encoder with a fixed grid of learned position embeddings for a $512\times384$ input. Each square crop is cut to the middle three quarters of its width, so the teacher reads $3\times768 = 2{,}304$ tokens. Here, UniBody keeps the body crop at its native $512$\,px, since a $448$\,px body crop falls outside the margin on the EMDB dataset. Hand crops are optional on this checkpoint, and we report UniBody both with the body crop alone (768 tokens) and with two $192$\,px hand crops (984 tokens). A hand crop covers a smaller grid than the encoder was trained on, so its tokens take the centered window of the learned grid rather than the whole grid resampled, which keeps the spacing between neighboring embeddings that the encoder expects. On each checkpoint, UniBody is distilled from Fast SAM~3D~Body running that checkpoint (\cref{sec:method:distill}).

\subsection{Label-free distillation}
\label{sec:method:distill}

UniBody is a student model trained to reproduce Fast SAM~3D~Body. The teacher is run once over the images of COCO \texttt{train2017} and \texttt{unlabeled2017}~\cite{lin2014microsoft} and MPII~\cite{andriluka20142d}, without their labels. The people and their wrists are found by the pipeline's own pose detector. We keep the teacher's final fused output for every detected person: the body and hand pose parameters, the 3D and 2D keypoints and the camera. The student is trained on the same image (with the same detections) to predict that output. The loss is an $\ell_1$ distance on the 3D keypoints, the 2D keypoints, the hand pose parameters, and the camera.

Importantly, the teacher's hands come from two different sources: from its hand decoder where the fusion rule accepted it (about a fifth of the hands), and from its body decoder everywhere else. The two estimates of the same hand are typically about 4\,cm apart. Accordingly, we average the hand terms separately over accepted and rejected hands and weight the two groups equally so that the student learns both kinds of labels and neither overpowers the other.

Since UniBody is initialized with its teacher's parameters, training is short. We train the encoder and decoder together for 20,000 steps with AdamW~\cite{loshchilov2017decoupled} and a batch size of 32, at learning rates of $2\times10^{-6}$ for the encoder and $5\times10^{-6}$ for the decoder, heads and scale embeddings, with 1,000 warm-up steps followed by cosine annealing. We evaluate an exponential moving average of the weights ($\beta = 0.9995$). The training set holds 207,085 people. As the images come without camera calibration, each is given a random focal length, the image diagonal times a factor drawn log-uniformly from $[0.5, 2]$, the same for the teacher and the student. The whole process costs about 14 GPU-hours: 9 A100-hours for the teacher pass and 4.5 H200-hours of training.

\section{Experimental Setup}
\label{sec:setup}

We evaluate on five benchmarks covering the whole body, the body alone, hands, and video. These include \textbf{(1)} EHF~\cite{pavlakos2019expressive}, which measures the whole mesh including the hands using the Procrustes-Aligned Per-Vertex Error (PA-PVE). \textbf{(2)} 3DPW~\cite{von2018recovering} and \textbf{(3)} EMDB~\cite{kaufmann2023emdb} both measure the body ``in the wild'' with the Mean Per-Joint Position Error (MPJPE) and the Procrustes-Aligned MPJPE (PA-MPJPE). On 3DPW, we use the full test set in \cref{tab:main} and a fixed 297-frame subset of it for the ablations and the comparison with other methods. EMDB also measures temporal jitter with the acceleration error. \textbf{(4)} CMU Panoptic~\cite{PanopticStudio, simon2017hand} measures 3D hands with PA-MPJPE and the wrist-aligned hand error (hand MPJPE after aligning the wrists, without rotation alignment; also reported on EHF). Finally, \textbf{(5)} COCO-WholeBody~\cite{jin2020whole} is used for 2D hands and body with the hand Normalized Mean Error (NME, normalized by the hand-box size) and the Percentage of Correct Keypoints at a threshold of 5\% on the person-box size (PCK@0.05). In total, we report 20 metrics: \cref{tab:main} shows 8 and \suppref{tab:supp:full} lists all of them.

Our direct baseline (and the teacher model) is Fast SAM~3D~Body in its released configuration, on both released checkpoints of SAM~3D~Body (DINOv3 and ViT-H). We also compare with SAM~3D~Body as released, OSX-L~\cite{lin2023one}, SMPLer-X~\cite{cai2023smpler}, AiOS~\cite{sun2024aios} and Multi-HMR~2~\cite{fiche2026multi}, each with its official code and weights, on the same images and with the same evaluation code. Multi-HMR~2 predicts a different body model, so we compare only its hands.

We say that a model matches its teacher within a margin on a metric when the paired 95\% bootstrap interval of the difference contains zero, or when the difference is below a fixed margin: 1\,mm for 3D errors, 0.5 points for 2D metrics and 0.5\,m/s$^2$ for acceleration. This rule was fixed prior to the evaluation, and its margins exceed twice any difference between training seeds (\seesupp{sec:supp:full}).

Finally, to evaluate speed, we time one image with $N$ people, excluding person detection, and measure each model against its baseline in the same run. Reported times are on an A100 unless stated otherwise. We repeat the comparison on an H100 and an H200 in \suppref{sec:supp:gpus}. Against other methods, every method is timed for one person as released, on four COCO-WholeBody images, in separate runs shared by all methods. On these images, smaller than the 3DPW frame of \cref{tab:efficiency}, SAM~3D~Body is $8.4\times$ slower than UniBody rather than $8.9\times$, partly because it cuts its hand crops from the whole image on the CPU.

\section{Results \& Discussion}
\label{sec:results-discussion}

\subsection{Main results}
\label{sec:main-results}

\begin{table}[t]
  \centering
  \caption{UniBody against its teacher, Fast SAM~3D~Body, on both backbones. Errors in mm: EHF PA-PVE of the whole mesh and of the hands, 3DPW PA-MPJPE on the test set, EMDB MPJPE and Panoptic hand PA-MPJPE. EMDB acceleration error in m/s$^2$, COCO-WholeBody hand NME and body PCK@0.05 in percent. Best value underlined, arrows mark the better direction. ``Worse'' counts the metrics, out of the 20 listed in \suppref{sec:supp:full}, on which a model is worse than its teacher by more than the margin (\cref{sec:setup}). Speedup reported on an A100. }
  \label{tab:main}
  \footnotesize
  \setlength{\tabcolsep}{3.5pt}
  \begin{adjustbox}{max width=\linewidth}%
  \begin{tabular}{@{}ll cc ccc@{}}
    \toprule
     & & \multicolumn{2}{c}{\textbf{DINOv3}} & \multicolumn{3}{c}{\textbf{ViT-H}} \\
    \cmidrule(lr){3-4} \cmidrule(l){5-7}
     & & \textbf{Teacher} & \textbf{\ours{}} & \textbf{Teacher} & \textbf{\ours{}} & \textbf{\ours{}} \\
    \midrule
    Crops (px) & body  & 512 & 448 & 512 & 512 & 512 \\
               & hands & $2{\times}512$ & $2{\times}160$ & $2{\times}512$ & -- & $2{\times}192$ \\
    \multicolumn{2}{@{}l}{Tokens} & 3,072 & 984 & 2,304 & 768 & 984 \\
    \midrule
    EHF      & all $\downarrow$      & \underline{29.61} & 29.86 & \underline{32.30} & 32.40 & 32.42 \\
             & hands $\downarrow$    & 10.86 & \underline{10.65} & \underline{10.20} & 10.48 & 10.33 \\
    3DPW     & PA-MPJPE $\downarrow$ & 35.95 & \underline{35.85} & \underline{34.75} & 34.95 & 34.97 \\
    EMDB     & MPJPE $\downarrow$    & \underline{62.38} & 63.03 & \underline{63.14} & 63.73 & 63.57 \\
             & accel. $\downarrow$   & 14.08 & \underline{13.08} & 14.21 & 12.30 & \underline{12.28} \\
    Panoptic & hand $\downarrow$     & \underline{8.28} & 8.46 & \underline{8.46} & 8.77 & 8.53 \\
    COCO-WB  & hand NME $\downarrow$ & 31.89 & \underline{29.33} & 29.73 & \underline{27.59} & 27.71 \\
             & body PCK $\uparrow$ & 82.27 & \underline{82.59} & 82.79 & 83.18 & \underline{83.29} \\
    \midrule
    \multicolumn{2}{@{}l}{Worse (of 20) $\downarrow$} & -- & 0 & -- & 0 & 0 \\
    \midrule
    Speedup $\uparrow$ & 1 person  & 1.00 & \underline{1.77} & 1.00 & \underline{2.00} & 1.65 \\
             & 4 people  & 1.00 & \underline{2.39} & 1.00 & \underline{2.32} & 1.97 \\
             & 16 people & 1.00 & \underline{3.12} & 1.00 & \underline{3.03} & 2.43 \\
    \bottomrule
  \end{tabular}
  \end{adjustbox}
\end{table}

Our central result is shown in \cref{tab:main}: on both released backbones (DINOv3 and ViT-H), UniBody is not worse than Fast SAM~3D~Body by more than the margin on any of the 20 metrics studied, while using about a third of the tokens and a single decoder. With DINOv3 as the backbone, this makes it $1.8\times$ faster for one person and $3.1\times$ faster for 16 (we explain the growth in gain with the number of people in \cref{sec:efficiency}). Rather than degrading accuracy, UniBody is even more accurate than its teacher on several metrics: temporal jitter on EMDB drops from $14.1$ to $13.1\text{\,m/s}^2$ on DINOv3 (an improvement that disappears when replacing our crop sampling with standard bilinear interpolation, \seesupp{tab:supp:ablations}). The in-the-wild hand error on COCO-WholeBody drops too, from $31.9\%$ to $29.3\%$ NME.

Hand crops also affect the backbones differently. On ViT-H, they are optional. Using only the 768-token body crop matches the teacher across all metrics (including hand pose), while running $2.0\times$ faster for one person and $3.0\times$ faster for 16. Including the hand crops results in minor accuracy gains at the expense of throughput. On DINOv3, however, hand crops remain necessary to match the teacher (\cref{sec:ablations}).

\begin{figure*}[tbp]
    \centering
    \includegraphics[width=\linewidth]{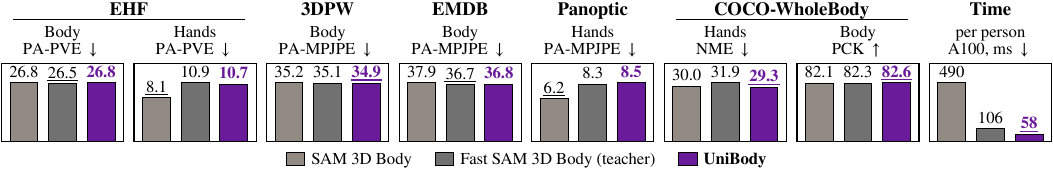}
    \caption{SAM~3D~Body, Fast SAM~3D~Body (UniBody's teacher), and UniBody on each benchmark (errors in mm, COCO-WholeBody in percent, arrows mark the better direction, best underlined, 3DPW on its 297-frame subset), with time per person on an A100 as in \cref{tab:methods}. UniBody matches its teacher throughout; both trail SAM~3D~Body on the 3D hands of EHF and Panoptic (\cref{sec:main-results}).}
    \label{fig:do-we-match}
\end{figure*}

Against the SAM~3D~Body foundation model (\cref{fig:do-we-match}), UniBody achieves more than an $8\times$ per-person speedup. Across body metrics, all three models perform comparably: UniBody matches or improves upon SAM~3D~Body on EHF, 3DPW, COCO-WholeBody, and Procrustes-aligned EMDB, while reducing temporal jitter from $15.6$ to $13.1\text{\,m/s}^2$.  Its unaligned EMDB error is higher by $1.5\text{\,mm}$ ($63.0$ vs.\ $61.5\text{\,mm}$). The primary discrepancy lies in 3D hand reconstruction, where SAM~3D~Body outperforms UniBody by $2.6\text{\,mm}$ on EHF ($8.1$ vs.\ $10.7\text{\,mm}$) and $2.3\text{\,mm}$ on Panoptic ($6.2$ vs.\ $8.5\text{\,mm}$). Crucially, this gap is inherited from the Fast SAM~3D~Body teacher, which exhibits nearly identical hand errors ($10.9$ and $8.3\text{\,mm}$).

We trace this degradation back to a single design choice in Fast SAM~3D~Body. While the original SAM~3D~Body centers each hand crop on the hand predicted by its body decoder, Fast SAM~3D~Body places a square crop around the 2D detector's wrist keypoint to avoid waiting for the body decoder, leaving the hand off-center. Reverting this single change restores the teacher's hand accuracy to match SAM~3D~Body ($8.3$ and $6.5\text{\,mm}$) without affecting body accuracy (\seesupp{tab:supp:handboxes}). Since UniBody is distilled from Fast SAM~3D~Body and uses the same wrist-centered crops, it inherits this error. Distilling from the corrected teacher, however, recovers roughly $40\%$ of the hand accuracy gap with no inference overhead. We attribute the rest to UniBody's own wrist-centered input crops. 

\subsection{Efficiency}
\label{sec:efficiency}

We break down the computation cost, parameter count, latency and peak memory of the methods in \cref{tab:efficiency}. As a direct consequence of reducing vision tokens to a third of the original, UniBody requires $3.2\times$ fewer FLOPs per person than Fast SAM~3D~Body ($1.82$ vs.\ $5.81$\,TFLOPs on DINOv3), as the encoder accounts for over $90\%$ of total compute. Removing the hand decoder eliminates about 40M parameters (48M with its prediction heads, as in \cref{fig:System-Diagram}), and peak memory for 64 people falls by more than half, from 12.5 to 5.8\,GB.

Wall-clock latency, on the other hand, scales differently across batch sizes because small and large groups (of people in a frame) hit different architectural bottlenecks. For a single person, the GPU is underutilized, and latency is governed by sequential decoder depth rather than encoder arithmetic. Shrinking the body crop barely shifts single-person speedup ($1.7\times$–$1.9\times$; \cref{tab:ablations}), while removing the hand decoder and fusion stage drives most of the gain ($1.77\times$ vs.\ $1.25\times$ at a fixed $984$ tokens\supponly{; \cref{tab:why}}). As we increase the number of people, the encoder throughput dominates, and speedups scale with token reduction ($2.4\times$ for $4$ people, $3.1\times$ for $16$, and over $3.5\times$ for $64$). Against SAM~3D~Body, UniBody is $8.9\times$ faster for one person and $7.5\times$ for 16. The speedup holds across GPUs and with the person detector included (\seesupp{sec:supp:gpus}).

\begin{figure}[t]
    \centering
    \includegraphics[width=1\linewidth]{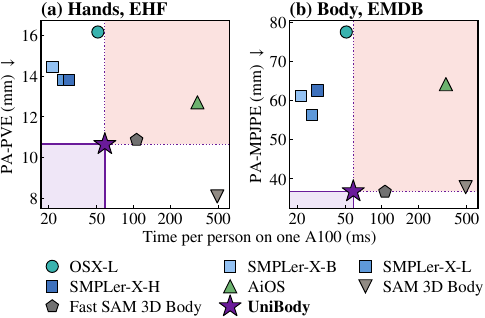}
    \caption{Performance against time per person on an A100, each method as released. \textbf{(a)} Hands: EHF PA-PVE. \textbf{(b)} Body: EMDB PA-MPJPE. The purple region holds methods both faster and more accurate than UniBody and is empty in both panels; the red region holds methods both slower and less accurate. Multi-HMR~2 predicts a different body model and is left out.}
    \label{fig:main-accuracy-vs-time}
\end{figure}

Finally, \cref{fig:main-accuracy-vs-time} and \cref{tab:methods} situate \ours{} on the speed–accuracy Pareto frontier against existing whole-body methods (all benchmarked per person as released). No baseline outperforms UniBody in both speed and accuracy on any benchmark (the other benchmarks in \suppref{fig:supplementary-accuracy-vs-time}). Faster methods (SMPLer-X, OSX-L, and Multi-HMR~2) incur at least $1.2\times$ UniBody's error on every comparable metric, while AiOS is both slower and less accurate. Overall, UniBody achieves the best mean rank across benchmarks, and is the fastest model at SAM~3D~Body-level accuracy. 

\begin{table}[h]
  \centering
  \caption{Cost on one A100 (80\,GB). SAM~3D~Body runs as released (eager, encoder in bf16, decoders in fp32). All other models run compiled in bf16. TFLOPs per person, learned parameters of the encoder and decoders in millions (without the prediction heads), time for one image with 1 to 64 people, and peak GPU memory for 64 people. Best value of each backbone underlined. Ratios of these times differ by up to $0.2\times$ from the speedups of \cref{tab:main} and the text, which compare both models within the same run.}
  \label{tab:efficiency}
  \footnotesize
  \setlength{\tabcolsep}{3pt}
  \begin{adjustbox}{max width=\linewidth}%
  \begin{tabular}{@{}ll ccc ccc@{}}
    \toprule
     & & \multicolumn{3}{c}{\textbf{DINOv3}} & \multicolumn{3}{c}{\textbf{ViT-H}} \\
    \cmidrule(lr){3-5} \cmidrule(l){6-8}
     & & \begin{tabular}{@{}c@{}}\textbf{SAM~3D}\\\textbf{Body}\end{tabular} & \textbf{Teacher} & \textbf{\ours{}} & \textbf{Teacher} & \textbf{\ours{}} & \textbf{\ours{}} \\
    \midrule
    Crops (px) & body  & 512 & 512 & 448 & 512 & 512 & 512 \\
               & hands & $2{\times}512$ & $2{\times}512$ & $2{\times}160$ & $2{\times}512$ & -- & $2{\times}192$ \\
    \multicolumn{2}{@{}l}{Tokens} & 3,072 & 3,072 & 984 & 2,304 & 768 & 984 \\
    \midrule
    TFLOPs     & per person & 5.85 & 5.81 & \underline{1.82} & 3.28 & \underline{1.09} & 1.37 \\
    Params (M) & & 920 & 920 & \underline{880} & 711 & \underline{671} & \underline{671} \\
    \midrule
    Time (ms)  & 1 person  & 507   & 101   & \underline{57}  & 94    & \underline{49}  & 51 \\
               & 4 people  & 718   & 217   & \underline{89}  & 170   & \underline{71}  & 85 \\
               & 16 people & 1,578 & 675   & \underline{209} & 445   & \underline{138} & 178 \\
               & 64 people & 4,983 & 2,521 & \underline{705} & 1,439 & \underline{424} & 554 \\
    \midrule
    Memory (GB) & 64 people & 10.1 & 12.5 & \underline{5.8} & 10.6 & \underline{4.3} & 5.6 \\
    \bottomrule
  \end{tabular}
  \end{adjustbox}
\end{table}

\begin{table*}[t]
  \centering
  \caption{Speed and performance of every method, each as released. Errors in mm: EHF PA-PVE, and PA-MPJPE on 3DPW (297-frame subset), EMDB and Panoptic; COCO-WholeBody hand NME and body PCK@0.05 in percent. Best of each column underlined; rows by mean rank over the seven accuracy columns. AiOS and Multi-HMR~2 detect people in the whole image; the others get a person box. Multi-HMR~2 predicts another body model~\cite{bregier2026human}, so only its hand scores are comparable.}
  \label{tab:methods}
  \footnotesize
  \setlength{\tabcolsep}{6pt}
  \begin{tabular}{@{}l ccc cc c c c cc@{}}
    \toprule
     & \multicolumn{3}{c}{\textbf{Time per person (ms)}} & \multicolumn{2}{c}{\textbf{EHF}} & \textbf{3DPW} & \textbf{EMDB} & \textbf{Panoptic} & \multicolumn{2}{c}{\textbf{COCO-WB}} \\
    \cmidrule(lr){2-4} \cmidrule(lr){5-6} \cmidrule(lr){7-7} \cmidrule(lr){8-8} \cmidrule(lr){9-9} \cmidrule(l){10-11}
    \textbf{Method} & A100 & H100 & H200 & body $\downarrow$ & hands $\downarrow$ & body $\downarrow$ & body $\downarrow$ & hands $\downarrow$ & hands $\downarrow$ & body $\uparrow$ \\
    \midrule
    \ours{} & 58 & 38 & 38 & 26.8 & 10.7 & \underline{34.9} & 36.8 & 8.5 & \underline{29.3} & \underline{82.6} \\
    Fast SAM~3D~Body & 106 & 63 & 62 & \underline{26.5} & 10.9 & 35.1 & \underline{36.7} & 8.3 & 31.9 & 82.3 \\
    SAM~3D~Body & 490 & 342 & 346 & 26.8 & \underline{8.1} & 35.2 & 37.9 & \underline{6.2} & 30.0 & 82.1 \\
    SMPLer-X-L & 26 & 18 & 18 & 36.0 & 13.8 & 48.3 & 56.3 & 13.1 & 62.7 & 60.1 \\
    AiOS & 337 & 250 & 246 & 31.4 & 12.7 & 54.2 & 64.2 & 15.6 & 37.9 & 72.7 \\
    SMPLer-X-H & 29 & 20 & 19 & 38.2 & 13.8 & 51.6 & 62.5 & 14.1 & 59.7 & 63.7 \\
    SMPLer-X-B & \underline{22} & \underline{15} & \underline{15} & 38.4 & 14.4 & 50.7 & 61.2 & 14.7 & 67.4 & 56.1 \\
    OSX-L & 51 & 36 & 36 & 45.0 & 16.2 & 58.4 & 77.5 & 15.4 & 64.4 & 65.3 \\
    Multi-HMR~2 & 51 & 35 & 33 & -- & -- & -- & -- & 13.9 & 54.1 & -- \\
    \bottomrule
  \end{tabular}
\end{table*}

\begin{table*}[t]
  \centering
  \caption{Ablations on DINOv3. Differences to \ours{} ($448 + 2{\times}160$) in the units of \cref{tab:main}, signed so that positive is worse; 3DPW on its 297-frame subset. $^*$: the paired 95\% interval excludes zero. The second seed shows the spread between two training runs. ``Worse'' counts the metrics, out of the 17 metrics that remain without the full 3DPW test set, on which a model is worse than the teacher by more than the margin. Speedup over the teacher on an A100 for 1, 4 and 16 people per image. Best change in each column underlined.}
  \label{tab:ablations}
  \small
  \begin{adjustbox}{max width=\textwidth}%
  \begin{tabular}{@{}l r cc c cc c cc c ccc@{}}
    \toprule
     & & \multicolumn{2}{c}{\textbf{EHF}} & \textbf{3DPW} & \multicolumn{2}{c}{\textbf{EMDB}} & \textbf{Panoptic} & \multicolumn{2}{c}{\textbf{COCO-WB}} & & \multicolumn{3}{c}{\textbf{Speedup}} \\
    \cmidrule(lr){3-4} \cmidrule(lr){5-5} \cmidrule(lr){6-7} \cmidrule(lr){8-8} \cmidrule(lr){9-10} \cmidrule(l){12-14}
    \textbf{Change} & \textbf{Tokens} & all & hands & PA & MPJPE & accel. & hand & hand & body & \textbf{Worse (of 17)} & 1 & 4 & 16 \\
    \midrule
    \ours{}, $448 + 2{\times}160$ (reference) & 984 & -- & -- & -- & -- & -- & -- & -- & -- & 0 & 1.77 & 2.39 & 3.12 \\
    \quad second seed & 984 & $-0.02$ & $-0.10^*$ & $+0.11^*$ & $+0.03$ & $+0.04^*$ & $-0.04^*$ & $-0.13$ & $-0.05$ & 0 & 1.77 & 2.39 & 3.12 \\
    \midrule
    \multicolumn{14}{@{}l}{\textbf{Crop sizes}} \\
    \quad hand crops $112$\,px & 882 & $+0.24^*$ & $+0.09^*$ & $+0.04$ & $+0.01$ & $+0.02$ & $+0.09^*$ & $-0.07$ & $-0.01$ & \underline{0} & 1.79 & 2.50 & 3.38 \\
    \quad hand crops $224$\,px & 1,176 & $+0.26^*$ & $+0.07^*$ & $+0.06^*$ & $+0.19^*$ & $+0.05$ & $\underline{-0.11^*}$ & $-0.23^*$ & $\underline{-0.16^*}$ & 1 & 1.79 & 2.21 & 2.73 \\
    \quad body crop $384$\,px & 776 & $+0.76^*$ & $+0.09$ & $+0.13$ & $+0.99^*$ & $+1.05^*$ & $-0.08^*$ & $-0.03$ & $+0.06$ & 3 & 1.90 & 2.73 & \underline{3.73} \\
    \quad body crop $512$\,px & 1,224 & $\underline{-0.11}$ & $\underline{-0.06}$ & $\underline{0.00}$ & $-0.45^*$ & $\underline{-0.85^*}$ & $+0.08^*$ & $\underline{-0.26^*}$ & $-0.01$ & \underline{0} & 1.71 & 2.05 & 2.47 \\
    \midrule
    \multicolumn{14}{@{}l}{\textbf{No hand crops}} \\
    \quad body crop $448$\,px & 784 & $+0.57^*$ & $+0.41^*$ & $+0.08^*$ & $-0.16$ & $+0.09$ & $+0.33^*$ & $-0.08$ & $-0.02$ & 3 & \underline{2.25} & \underline{2.80} & 3.72 \\
    \quad body crop $512$\,px (similar budget) & 1,024 & $+0.29$ & $+0.38^*$ & $+0.03$ & $\underline{-0.93^*}$ & $-0.80^*$ & $+0.34^*$ & $-0.23^*$ & $-0.05$ & 1 & 2.15 & 2.53 & 3.09 \\
    \midrule
    \multicolumn{14}{@{}l}{\textbf{Decoder}} \\
    \quad first 4 of 6 layers, not retrained & 984 & $+0.16^*$ & $-0.04^*$ & $+0.14^*$ & $-0.05$ & $-0.06^*$ & $+0.03^*$ & $-0.04$ & $+0.12$ & \underline{0} & 1.92 & 2.45 & 3.21 \\
    \quad 3 layers, retrained & 984 & $+0.45^*$ & $+0.07^*$ & $+0.26^*$ & $+0.61^*$ & $+0.09^*$ & $+0.05^*$ & $+0.20$ & $+0.25^*$ & 2 & 2.12 & \underline{2.80} & 3.37 \\
    \quad decoder frozen & 984 & $+0.69^*$ & $+0.24^*$ & $+0.02$ & $-0.28^*$ & $+0.10^*$ & $+0.45^*$ & $-0.13$ & $+0.08$ & 2 & 1.77 & 2.39 & 3.12 \\
    \bottomrule
  \end{tabular}
  \end{adjustbox}
\end{table*}

\subsection{Energy}
\label{sec:energy}

To complement the efficiency metrics, we also consider the accelerator energy consumption, which directly governs operating expenses and thermal budgets. On an A100, an H100 and an H200, we read the GPU board's cumulative energy counter (through NVIDIA's NVML) before and after at least 20\,s of back-to-back inference on the inputs and timed region of \cref{sec:efficiency}, and divide the difference by the number of frames or people processed, or by the elapsed time for the mean power. The counter covers the whole board, idle power included, but not the host CPU (full protocol in \suppref{sec:supp:energy}). 

\begin{figure*}[t]
    \begin{minipage}[t]{\columnwidth}
        \includegraphics[width=\linewidth]{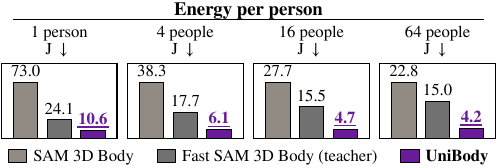}
        \caption{Per-person energy on an A100 ($80$\,GB) for $1$–$64$ people per image, with the setup of \cref{tab:efficiency} (SAM~3D~Body eager, all others compiled in \texttt{bf16}). Values in \suppref{tab:supp:energy}.}
        \label{fig:main-energy-person}
    \end{minipage}\hfill
    \begin{minipage}[t]{\columnwidth}
        \includegraphics[width=\linewidth]{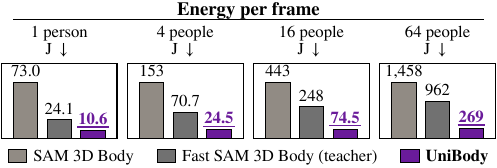}
        \caption{Per-frame energy (one input image with $1$–$64$ people), with the A100 and setup of \cref{fig:main-energy-person}. UniBody processes four people for about the energy its teacher spends on one.}
        \label{fig:main-energy-frame}
    \end{minipage}
\end{figure*}

As shown in \cref{fig:main-energy-person}, UniBody's energy savings match or exceed its latency speedups. For a single person, on an A100, it consumes $2.3\times$ less energy than Fast SAM~3D~Body ($10.6$ vs.\ $24.1$\,J), exceeding its $1.8\times$ latency speedup, as processing a third of the tokens through a single decoder also lowers average board power ($176$ vs.\ $227$\,W\supponly{, \cref{tab:supp:energy-power}}). At larger batch sizes, both models approach the GPU's thermal design power and energy reductions converge to the runtime speedup ($3.3\times$ at $16$ people, $3.6\times$ at $64$). Similar savings hold on the H100 and H200; with the ViT-H backbone, they stay $3$–$10\%$ below the speedups from $16$ people on (\seesupp{tab:supp:energy-gpus}).

Per frame (\cref{fig:main-energy-frame}), UniBody processes four times as many people as its teacher for at most $8.5\%$ more energy (worst case: $269$\,J for $64$ people vs.\ $248$\,J for $16$), and $16$ people for about what SAM~3D~Body spends on one ($74.5$ vs.\ $73.0$\,J).

The single-decoder consolidation contributes directly to these gains: at a matched $984$ tokens, UniBody requires $18$–$26\%$ less energy than the two-decoder pipeline across every GPU and crowd size\supponly{ (\cref{sec:supp:energy})}. Relative to the original SAM~3D~Body, we reduce energy by $6.9\times$ for $1$ person and $5.9\times$ for $16$. This is below the runtime speedups, because eager execution leaves the GPU mostly idle ($132$\,W mean draw at $1$ person). Together, the runtime and power savings improve the energy–delay product over Fast SAM~3D~Body by roughly $4\times$ for $1$ person and $13\times$ for $64$.

Against the other methods, energy mirrors time (\cref{fig:main-accuracy-vs-time}): no baseline is both lower-energy and more accurate on any benchmark or GPU (\seesupp{sec:supp:energy}). We note that training UniBody incurs a one-time cost of at most $6.8$\,kWh (teacher labeling plus distillation), which is made up for after roughly $1.8\times 10^6$ single-person A100 inferences (equivalent to $17$\,hours of $30$\,fps video).

\subsection{Qualitative Results}
\label{sec:qualitative}

\begin{figure*}[!t]
    \centering
    \includegraphics[width=\linewidth]{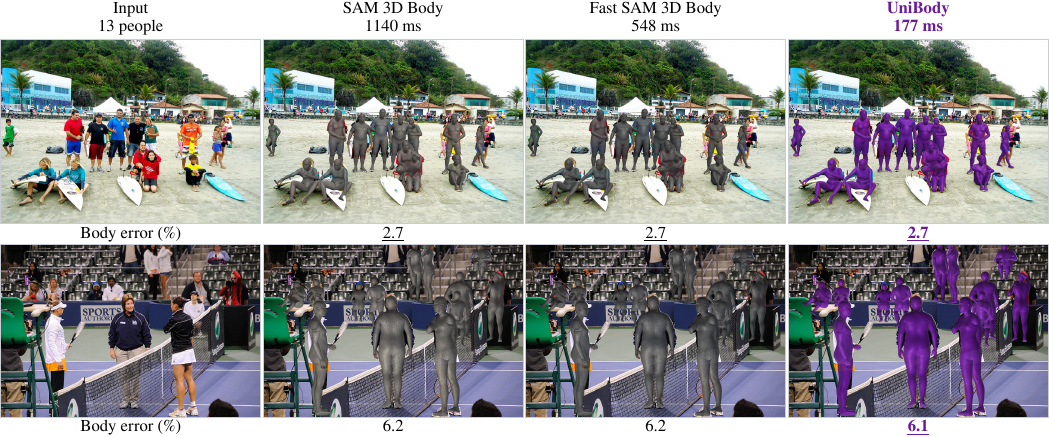}
    \caption{Selected multi-person reconstructions on COCO-WholeBody (validation set). Number under each panel is the body error: the mean 2D distance over the annotated body keypoints from shoulders to ankles, as a percentage of the person-box size, averaged over the frame's people (lower is better, best underlined). Numbers under each method's name are the time for the whole frame, measured on an A100 and averaged over two frames.}
    \label{fig:qual-multi}
\end{figure*}

We present qualitative results in two settings that are important for UniBody: multi-person frames, and the reconstruction of the hands (given that there is no hand decoder in the pipeline). For multi-person frames, Fig.~\ref{fig:qual-multi} shows two examples, each with 13 people. Visually, we can observe that UniBody's meshes are very similar to those of both the original SAM~3D~Body and Fast SAM~3D~Body, with practically the same body error. Crucially, while SAM~3D~Body and Fast SAM~3D~Body take 1,140\,ms and 548\,ms per frame, respectively, UniBody takes only 177\,ms. This represents a $6.4\times$ speedup over SAM~3D~Body, and a $3.1\times$ speedup over Fast SAM~3D~Body. 

\begin{figure*}[!t]
    \centering
    \includegraphics[width=\linewidth]{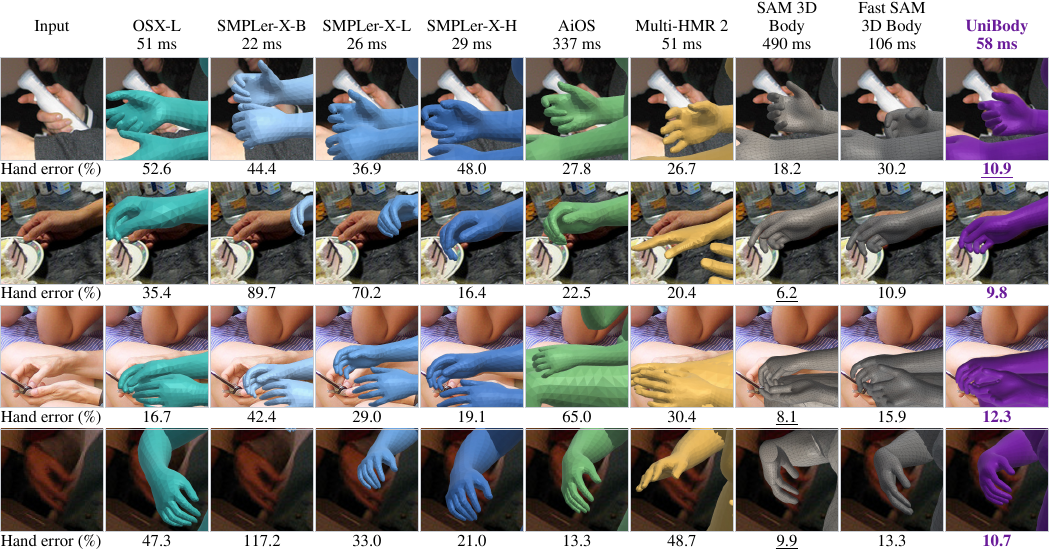}
    \caption{Selected hand reconstructions on COCO-WholeBody (validation set, 300 people). Number under each panel is the hand error: the mean 2D distance between predicted and annotated hand keypoints, as a percentage of the hand-box size (underlined is best). Numbers below each method's name are the time per person on an A100.}
    \label{fig:qual-hands}
\end{figure*}

For the hands, Fig.~\ref{fig:qual-hands} shows selected examples, compared to all the methods evaluated in this study. Note that UniBody is not the fastest method evaluated here (as shown in earlier sections). However, in one of the four examples, UniBody has the lowest hand error, and in the other three, it is only behind SAM~3D~Body (which takes 490\,ms as opposed to our 58\,ms). In all four examples, UniBody outperforms its teacher, Fast SAM~3D~Body. The fastest method shown here is SMPLer-X-B, which runs at 22\,ms while its hand error spans 42.4--117.2\%. 

Finally, an expanded version of the qualitative hands figure and a qualitative view of whole-body reconstructions, with people drawn at random with a fixed seed, can be found in \suppref{supp:qualitative}.

\subsection{Ablations}
\label{sec:ablations}

We isolate individual design choices on DINOv3 in \cref{tab:ablations}. Across two training seeds, every metric shown there varies by at most $0.13$, which sets the noise floor for single-factor changes.

\paragraph{Single vs.\ two decoders} Preserving accuracy under aggressive token reduction requires single-decoder consolidation, not merely smaller inputs. Without retraining, the two-decoder teacher degrades across $11/17$ metrics on \ours{}'s crops, $8/17$ at its published $384$\,px resolution, and $12/17$ under token merging. Even when fine-tuned identically with \ours{}'s data, recipe, and schedule, it still regresses on $4$–$6$ metrics across seeds, learning rates, and hand-crop sizes, consistently losing $1$–$2$\,mm on EHF and EMDB body meshes as well as the wrist-aligned hand error on Panoptic. By contrast, \ours{} regresses on $0/17$ metrics (and only $1/17$ with the teacher's plain bilinear crops). At the same $984$-token budget, dropping the hand decoder and fusion stage also yields substantially higher speedups ($1.77\times$ vs.\ $1.25\times$ for $1$ person; $3.12\times$ vs.\ $2.47\times$ for $16$; \cref{fig:System-Diagram}\textbf{(c)} and \suppref{tab:why}).

\paragraph{Crop resolutions} Body crop resolution governs body accuracy. Shrinking the body crop to $384$\,px yields the highest speedup at $16$ people ($3.73\times$) but degrades EHF and EMDB by roughly $1$\,mm and regresses on $3/17$ metrics. Enlarging it to $512$\,px improves EMDB at a clear throughput cost ($2.47\times$ vs.\ $3.12\times$ at $16$ people). Thus, $448$\,px is the smallest body crop that matches the teacher. By contrast, hand crop resolution has minimal impact: across $112$–$224$\,px, no metric shown shifts by more than $0.26$. While $224$\,px misses one metric at the margin, $112$\,px keeps full parity and offers a slightly faster operating point ($3.38\times$ at $16$ people).

\paragraph{Necessity of hand crops} On DINOv3, hand crops cannot be replaced by a larger body crop. Removing them degrades hand accuracy on EHF and Panoptic and causes regressions on $3/17$ metrics, including two wrist-aligned hand errors. Reallocating that token budget to a $512$\,px body crop ($1{,}024$ vs.\ $984$ tokens) improves EMDB by nearly $1$\,mm but still fails on the Panoptic wrist-aligned hand error. While including hand crops lowers single-person speedup ($1.77\times$ vs.\ $2.15\times$), it costs nothing at $16$ people ($3.12\times$ vs.\ $3.09\times$).

\paragraph{Decoder adaptation and depth} Jointly fine-tuning the decoder is essential: keeping it frozen leaves a decoder that was never trained to read hand tokens, causing two regressions including the Panoptic wrist-aligned hand error. Conversely, decoder depth can be pruned: truncating inference to the first 4 of 6 layers (even without retraining) preserves all $17$ metrics while improving single-person speedup by $8\%$ ($1.92\times$ vs.\ $1.77\times$), whereas a three-layer decoder degrades two body metrics even after retraining. Both the 4-layer exit and the $112$\,px hand crops stay within the margin but lose accuracy on the EHF whole mesh ($+0.16$ and $+0.24$\,mm), so we keep the full configuration and treat them as faster operating points. Additional ablations in \suppref{tab:supp:ablations} show that training on COCO \texttt{train2017} alone suffices to match the teacher, and that ViT-H requires a $512$\,px body crop (every $448$\,px ViT-H variant misses one metric).

\section{Limitations and Future Work}
\label{sec:limitations}

As UniBody is trained via distillation from Fast SAM~3D~Body, it inherits certain systematic biases of its teacher. In particular, the 3D hand estimates trail the original SAM~3D~Body by $2.3$–$2.6$\,mm on EHF and Panoptic due to Fast SAM~3D~Body's wrist-centered hand crops. Distilling from a hand-centered teacher recovers roughly $40\%$ of this gap at no additional inference cost, and replacing wrist-centered crops inside \ours{} itself is a promising avenue to improve further. Our evaluation focuses on the two released  SAM~3D~Body backbones, where ViT-H achieves full parity without hand crops and DINOv3 still requires them. Explaining this architectural divergence remains an open question. Our energy measurements cover the GPU board rather than the whole host, and the training cost is an upper bound at rated power rather than a measurement. Moreover, all our timing and energy measurements are on data-center GPUs, and the evaluation of UniBody on edge and embedded platforms is left for future work. Since UniBody keeps its teacher's full image encoder, combining it with encoder-compression methods such as FAH~\cite{cao2026FAH} and FAB~\cite{cao2026FAB} is a natural next step.

\section{Conclusion}
\label{sec:conclusion}

Whole-body 3D mesh recovery models in the SAM~3D~Body family process hands through a second decoder, and reconcile body and hand predictions through a heuristic merge rule. We show that this two-decoder setup is redundant. By feeding a body crop and two compact hand crops into a unified decoder, UniBody stays within the matching margin of Fast SAM~3D~Body on all metrics and both released backbones, with roughly a third of the tokens. Trained purely through label-free distillation, UniBody runs $1.8\times$–$3.1\times$ faster than Fast SAM~3D~Body across $1$–$16$ people per image, and $7.5\times$–$8.9\times$ faster than SAM~3D~Body. Over the same range, it needs $2.3\times$–$3.3\times$ less GPU energy per frame than its teacher, and it processes four people for about the energy that its teacher spends on one. No baseline is simultaneously more energy-efficient and more accurate. Under identical compact inputs and training, the two-decoder pipeline loses accuracy, so the single-decoder design is what enables this aggressive token reduction.

\section*{Acknowledgment}
This work has received funding from the Swiss State Secretariat for Education, Research and Innovation (SERI) under contract No.~24.00259, as part of STELEC (Sustainable Textile Electronics), which has received funding from the European Union's Horizon Europe research and innovation programme under grant agreement No.~101162257. We thank the Integrated Computing Platform (ICP) at EPFL for its service infrastructure, and the AIT Lab team at ETH Zürich for providing the EMDB dataset.

\bibliographystyle{IEEEtran}
\bibliography{main}

\ifpreprint
\twocolumn[{%
    \centering
    \Large
    \textbf{\thetitle}\\
    \vspace{0.5em}Supplementary Material \\
    \vspace{1.0em}
    \par\normalsize
    \begin{minipage}{\textwidth}
  \expandafter\def\csname @captype\endcsname{table}
  \centering
  \caption{Every metric reported on both backbones. The teacher's value, and \ours{}'s difference to it for two training seeds (seed 1 is the model of \cref{tab:main}), signed so that positive is worse. Errors in mm, EMDB acceleration in m/s$^2$, COCO-WholeBody in percent. Wrist-aligned: hand joints compared after aligning the wrists, without rotation alignment. 3DPW on its test set (as in \cref{tab:main}) and on the 297-frame subset (as in \cref{tab:ablations}). $^*$: the paired 95\% interval excludes zero. }
  \label{tab:supp:full}
  \footnotesize
  \setlength{\tabcolsep}{2pt}
  \begin{tabular*}{\textwidth}{@{\extracolsep{\fill}}ll ccc ccccc@{}}
    \toprule
     & & \multicolumn{3}{c}{\textbf{DINOv3}} & \multicolumn{5}{c}{\textbf{ViT-H}} \\
    \cmidrule(lr){3-5} \cmidrule(l){6-10}
     & & & \multicolumn{2}{c}{\textbf{\ours{}}, $448 + 2{\times}160$} & & \multicolumn{2}{c}{\textbf{\ours{}}, $512$} & \multicolumn{2}{c}{\textbf{\ours{}}, $512 + 2{\times}192$} \\
    \cmidrule(lr){4-5} \cmidrule(lr){7-8} \cmidrule(l){9-10}
    \textbf{Benchmark} & \textbf{Metric} & \textbf{Teacher} & seed 1 & seed 2 & \textbf{Teacher} & seed 1 & seed 2 & seed 1 & seed 2 \\
    \midrule
    EHF & PA-PVE, all $\downarrow$ & 29.61 & $+0.25$ & $+0.23$ & 32.30 & $+0.10$ & $+0.29$ & $+0.11$ & $+0.23$ \\
     & PA-PVE, body $\downarrow$ & 26.50 & $+0.34^*$ & $+0.25$ & 28.05 & $+0.32^*$ & $+0.36^*$ & $+0.34^*$ & $+0.36^*$ \\
     & PA-PVE, hands $\downarrow$ & 10.86 & $-0.21$ & $-0.31$ & 10.20 & $+0.27$ & $+0.30$ & $+0.13$ & $+0.10$ \\
     & hand MPJPE, wrist-aligned $\downarrow$ & 24.06 & $+0.69$ & $+0.34$ & 25.77 & $-0.83$ & $-0.73$ & $-1.54$ & $-1.65$ \\
     & PVE $\downarrow$ & 35.45 & $+0.83^*$ & $+0.76^*$ & 40.15 & $-0.91^*$ & $-1.11^*$ & $-0.95^*$ & $-0.76^*$ \\
    \addlinespace[2pt]
    3DPW, test set & MPJPE $\downarrow$ & 56.79 & $+0.20$ & $+0.30^*$ & 56.11 & $+0.19$ & $+0.23$ & $+0.24$ & $+0.29$ \\
     & PA-MPJPE $\downarrow$ & 35.95 & $-0.10$ & $-0.02$ & 34.75 & $+0.20^*$ & $+0.19^*$ & $+0.22^*$ & $+0.23^*$ \\
     & PVE $\downarrow$ & 67.63 & $-0.48$ & $-0.40$ & 67.11 & $-0.20$ & $-0.14$ & $-0.16$ & $-0.11$ \\
    \addlinespace[2pt]
    3DPW, 297 frames & MPJPE $\downarrow$ & 55.27 & $+0.18$ & $+0.31^*$ & 54.23 & $+0.35^*$ & $+0.39^*$ & $+0.40^*$ & $+0.49^*$ \\
     & PA-MPJPE $\downarrow$ & 35.06 & $-0.15$ & $-0.04$ & 33.59 & $+0.21^*$ & $+0.18^*$ & $+0.24^*$ & $+0.28^*$ \\
     & PVE $\downarrow$ & 65.81 & $-0.79^*$ & $-0.68^*$ & 64.59 & $+0.13$ & $+0.16$ & $+0.18$ & $+0.26$ \\
    \addlinespace[2pt]
    EMDB & MPJPE $\downarrow$ & 62.38 & $+0.65^*$ & $+0.68^*$ & 63.14 & $+0.59^*$ & $+0.40^*$ & $+0.44^*$ & $+0.36^*$ \\
     & PA-MPJPE $\downarrow$ & 36.71 & $+0.10$ & $+0.12$ & 36.90 & $-0.06$ & $-0.03$ & $-0.06$ & $-0.04$ \\
     & PVE $\downarrow$ & 78.64 & $-0.58$ & $-0.51$ & 79.25 & $-0.42$ & $-0.57^*$ & $-0.67^*$ & $-0.67^*$ \\
     & acceleration $\downarrow$ & 14.08 & $-0.99^*$ & $-0.95^*$ & 14.21 & $-1.91^*$ & $-1.93^*$ & $-1.93^*$ & $-1.90^*$ \\
    \addlinespace[2pt]
    Panoptic & hand PA-MPJPE $\downarrow$ & 8.28 & $+0.19$ & $+0.14$ & 8.46 & $+0.32^*$ & $+0.35^*$ & $+0.07$ & $+0.02$ \\
     & hand MPJPE, wrist-aligned $\downarrow$ & 22.85 & $+0.26$ & $+0.35$ & 25.11 & $-0.65$ & $-0.76^*$ & $-1.18^*$ & $-1.32^*$ \\
    \addlinespace[2pt]
    COCO-WB & hand NME $\downarrow$ & 31.89 & $-2.56^*$ & $-2.68^*$ & 29.73 & $-2.14^*$ & $-2.15^*$ & $-2.02^*$ & $-2.24^*$ \\
     & hand NME, wrist-aligned $\downarrow$ & 28.09 & $-1.84^*$ & $-1.83^*$ & 25.48 & $-1.27^*$ & $-1.24^*$ & $-1.26^*$ & $-1.30^*$ \\
     & body PCK@0.05 $\uparrow$ & 82.27 & $-0.31^*$ & $-0.37^*$ & 82.79 & $-0.39^*$ & $-0.46^*$ & $-0.49^*$ & $-0.53^*$ \\
    \bottomrule
  \end{tabular*}
    \end{minipage}\par
    \vspace{\dbltextfloatsep}
}]
\appendices
\crefalias{section}{appendix}

\makeatletter
\setlength{\@dblfptop}{0pt}\setlength{\@dblfpsep}{\dblfloatsep}\setlength{\@dblfpbot}{0pt plus 1fil}
\setlength{\@fptop}{0pt}\setlength{\@fpsep}{\floatsep}\setlength{\@fpbot}{0pt plus 1fil}
\makeatother
\raggedbottom

\section{Full results}
\label{sec:supp:full}

All 20 metrics on both backbones are listed in \cref{tab:supp:full}, for two training seeds of each UniBody model. Based on the rule of  \cref{sec:setup}, no UniBody model across either seed is worse than its teacher by more than the margin on any metric. Every difference that is worse with an interval not containing zero stays below the margin (the largest being $0.83$\,mm for EHF PVE on DINOv3). Pairs of seeds differ by at most $0.35$\,mm on 3D metrics, $0.22$ points on 2D metrics and $0.04\text{\,m/s}^2$ on acceleration, less than half of each margin. Importantly, every model also lowers the EMDB acceleration error (by $0.95$ to $1.93\text{\,m/s}^2$) and the COCO-WholeBody hand NME (by $2.0$ to $2.7$ points).

\section{The hand gap to SAM~3D~Body}
\label{sec:supp:hands}

We remove, one at a time, the 4 changes through which Fast SAM~3D~Body alters SAM~3D~Body's predictions (\cref{tab:supp:handboxes}). The gap in performance for the hands comes from one change: Fast SAM~3D~Body cuts each hand crop as a square around the pose detector's wrist keypoint, whereas SAM~3D~Body crops tightly around the hand predicted by its body decoder. Restoring the original cropping brings the EHF and Panoptic hand errors to $8.3$ and $6.5$\,mm (against $8.1$ and $6.2$\,mm for the released model) and leaves every body metric unchanged. Restoring the second, keypoint-prompted body pass, which Fast SAM~3D~Body prunes, raises the whole-mesh EHF error from $29.6$ to $31.6$\,mm, which accounts for the released model's lower body accuracy. The remaining changes (the body model's pose corrections and an intermediate prediction after each decoder layer) do not impact any metric by more than $0.8$. Distilled from the teacher with the original crops, UniBody closes about $40\%$ of its own hand gap ($9.7$ and $7.5$\,mm), with its body errors within $0.3$\,mm of before.

\begin{table*}[t]
  \centering
  \caption{Fast SAM~3D~Body's changes, removed one at a time (DINOv3). Each indented row undoes one of Fast SAM~3D~Body's four changes; undoing all four gives back SAM~3D~Body exactly. rel.: hand MPJPE after aligning the wrists, without rotation alignment. The first row is the official code, as released.}
  \label{tab:supp:handboxes}
  \footnotesize
  \setlength{\tabcolsep}{4pt}
  \begin{tabular*}{\textwidth}{@{\extracolsep{\fill}}l cccc ccc cc@{}}
    \toprule
     & \multicolumn{4}{c}{\textbf{EHF} (mm)} & \multicolumn{3}{c}{\textbf{Panoptic} (mm)} & \multicolumn{2}{c}{\textbf{COCO-WB} (\%)} \\
    \cmidrule(lr){2-5} \cmidrule(lr){6-8} \cmidrule(l){9-10}
    \textbf{Model} & all & body & hands & rel. & body & hand & rel. & hand & body \\
    \midrule
    SAM~3D~Body as released & 30.9 & 26.8 & 8.1 & 15.2 & 29.8 & 6.2 & 16.6 & 30.0 & 82.1 \\
    \midrule
    Fast SAM~3D~Body & 29.6 & 26.5 & 10.9 & 24.1 & 28.1 & 8.3 & 22.9 & 31.9 & 82.3 \\
    \quad + hand crops from the body decoder & 29.6 & 26.5 & 8.3 & 15.7 & 28.1 & 6.5 & 16.9 & 29.8 & 82.3 \\
    \quad + second, prompted body pass & 31.6 & 27.8 & 10.9 & 24.2 & 30.0 & 8.3 & 22.9 & 35.2 & 81.9 \\
    \quad + pose correctives & 29.5 & 26.0 & 10.9 & 24.3 & 27.9 & 8.3 & 22.8 & 31.8 & 82.3 \\
    \quad + intermediate predictions & 29.5 & 26.4 & 10.7 & 23.3 & 27.9 & 8.1 & 22.7 & 31.7 & 82.4 \\
    \quad + all four & 30.9 & 26.8 & 8.1 & 15.2 & 29.8 & 6.2 & 16.6 & 30.0 & 82.1 \\
    \midrule
    \ours{}, taught by Fast SAM~3D~Body & 29.9 & 26.8 & 10.7 & 24.7 & 28.1 & 8.5 & 23.1 & 29.3 & 82.6 \\
    \ours{}, taught with the original's hand crops & 30.1 & 26.9 & 9.7 & 20.9 & 28.3 & 7.5 & 19.4 & 28.0 & 82.5 \\
    \bottomrule
  \end{tabular*}
\end{table*}

\section{Other GPUs and the person detector}
\label{sec:supp:gpus}

We repeat the timing of \cref{tab:efficiency} on three GPUs in \cref{tab:supp:gpus}. On DINOv3, UniBody is $1.6\times$ to $1.8\times$ faster than its teacher for one person and about $3.6\times$ for 64 on every GPU. Including the person detector, which both models share (12.7\,ms per image on an A100), UniBody is still $1.6\times$ faster for one person and $3.1\times$ for 16.

\begin{table}[t]
  \centering
  \caption{Speedup on three GPUs, compiled bf16, for 1 to 64 people per image (compared to Fast SAM~3D~Body). Both models are timed in the same run, and each speedup is the mean of two runs. ViT-H: \ours{} with the body crop only. The A100 row comes from separate runs and differs from \cref{tab:main} by up to $0.2\times$.}
  \label{tab:supp:gpus}
  \footnotesize
  \setlength{\tabcolsep}{2.5pt}
  \begin{adjustbox}{max width=\linewidth}%
  \begin{tabular}{@{}l ccccc ccccc@{}}
    \toprule
     & \multicolumn{5}{c}{\textbf{DINOv3}} & \multicolumn{5}{c}{\textbf{ViT-H}} \\
    \cmidrule(lr){2-6} \cmidrule(l){7-11}
     & \textbf{Teacher} & \multicolumn{4}{c}{\textbf{Speedup}} & \textbf{Teacher} & \multicolumn{4}{c}{\textbf{Speedup}} \\
    \cmidrule(lr){3-6} \cmidrule(l){8-11}
    \textbf{GPU} & ms & 1 & 4 & 16 & 64 & ms & 1 & 4 & 16 & 64 \\
    \midrule
    A100 80\,GB & 101 & 1.76 & 2.44 & 3.23 & 3.58 & 94 & 1.92 & 2.39 & 3.21 & 3.39 \\
    H100        & 63  & 1.60 & 2.54 & 3.06 & 3.65 & 57 & 1.93 & 2.54 & 3.40 & 3.62 \\
    H200        & 63  & 1.68 & 2.53 & 3.01 & 3.59 & 56 & 1.93 & 2.41 & 3.31 & 3.34 \\
    \bottomrule
  \end{tabular}
  \end{adjustbox}
\end{table}

\begin{figure*}[t]
    \centering
    \includegraphics[width=\linewidth]{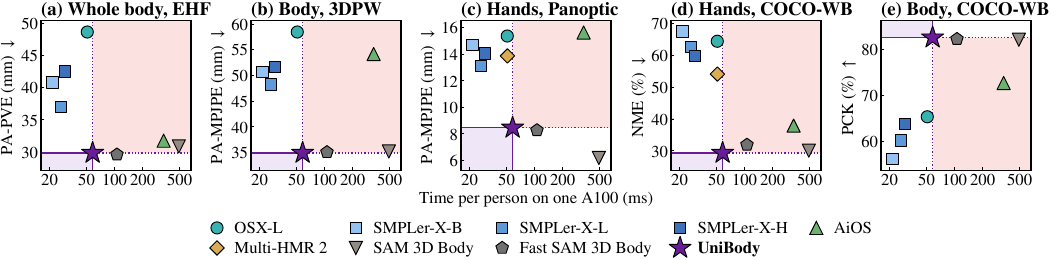}
    \caption{Accuracy against time per person on one A100 (in ms) on five metrics, as in \cref{fig:main-accuracy-vs-time}. The values are in \cref{tab:supp:methods}.}
    \label{fig:supplementary-accuracy-vs-time}
\end{figure*}

\section{Comparison with other methods}
\label{sec:supp:methods}

We extend \cref{fig:main-accuracy-vs-time} to every benchmark in \cref{fig:supplementary-accuracy-vs-time}, and list the values behind both figures, with the time per person on three GPUs, in \cref{tab:supp:methods}. \ours{} is the most accurate method on three of the eight metrics (3DPW and both COCO-WholeBody metrics) and within $0.4$\,mm of its teacher on the 3 where the teacher leads, while SAM~3D~Body leads on the two 3D hand metrics. Its speed advantage over the SAM~3D~Body models holds across GPUs: \ours{} is $1.8\times$ faster than Fast SAM~3D~Body and $8.4\times$ faster than SAM~3D~Body on the A100, and $1.6\times$ to $1.7\times$ and about $9\times$ on the H100 and H200.

\begin{table*}[t]
  \centering
  \caption{UniBody compared to whole-body methods. Same images, ground truth and metric code are used for all methods. Both SAM~3D~Body models use the DINOv3 backbone. Units and 3DPW subset as in \cref{tab:methods}. Best value underlined per column. For timing, we use one person and compare each method in the fastest configuration as per their released code. $^\ddagger$Multi-HMR~2 predicts the Anny body model, whose joints are not comparable on the body benchmarks, so we report its hands only. }
  \label{tab:supp:methods}
  \small
  \begin{adjustbox}{max width=\textwidth}%
  \begin{tabular}{@{}l cccccccc ccc@{}}
    \toprule
     & \multicolumn{3}{c}{\textbf{EHF}} & \textbf{3DPW} & \textbf{EMDB} & \textbf{Panoptic} & \multicolumn{2}{c}{\textbf{COCO-WB}} & \multicolumn{3}{c}{\textbf{ms per person}} \\
    \cmidrule(lr){2-4} \cmidrule(lr){5-5} \cmidrule(lr){6-6} \cmidrule(lr){7-7} \cmidrule(lr){8-9} \cmidrule(l){10-12}
    \textbf{Method} & all $\downarrow$ & body $\downarrow$ & hands $\downarrow$ & PA $\downarrow$ & PA $\downarrow$ & hand $\downarrow$ & hand $\downarrow$ & body $\uparrow$ & A100 & H100 & H200 \\
    \midrule
    OSX-L~\cite{lin2023one} & 48.7 & 45.0 & 16.2 & 58.4 & 77.5 & 15.4 & 64.4 & 65.3 & 51 & 36 & 36 \\
    SMPLer-X-B~\cite{cai2023smpler} & 40.8 & 38.4 & 14.4 & 50.7 & 61.2 & 14.7 & 67.4 & 56.1 & \underline{22} & \underline{15} & \underline{15} \\
    SMPLer-X-L~\cite{cai2023smpler} & 37.0 & 36.0 & 13.8 & 48.3 & 56.3 & 13.1 & 62.7 & 60.1 & 26 & 18 & 18 \\
    SMPLer-X-H~\cite{cai2023smpler} & 42.5 & 38.2 & 13.8 & 51.6 & 62.5 & 14.1 & 59.7 & 63.7 & 29 & 20 & 19 \\
    AiOS~\cite{sun2024aios} & 31.8 & 31.4 & 12.7 & 54.2 & 64.2 & 15.6 & 37.9 & 72.7 & 337 & 250 & 246 \\
    Multi-HMR~2$^\ddagger$~\cite{fiche2026multi} & -- & -- & -- & -- & -- & 13.9 & 54.1 & -- & 51 & 35 & 33 \\
    SAM~3D~Body~\cite{yang2026sam} & 30.9 & 26.8 & \underline{8.1} & 35.2 & 37.9 & \underline{6.2} & 30.0 & 82.1 & 490 & 342 & 346 \\
    Fast SAM~3D~Body~\cite{yang2026fast} & \underline{29.6} & \underline{26.5} & 10.9 & 35.1 & \underline{36.7} & 8.3 & 31.9 & 82.3 & 106 & 63 & 62 \\
    \ours{} & 29.9 & 26.8 & 10.7 & \underline{34.9} & 36.8 & 8.5 & \underline{29.3} & \underline{82.6} & 58 & 38 & 38 \\
    \bottomrule
  \end{tabular}
  \end{adjustbox}
\end{table*}

\begin{figure*}[t]
    \centering
    \includegraphics[width=\linewidth]{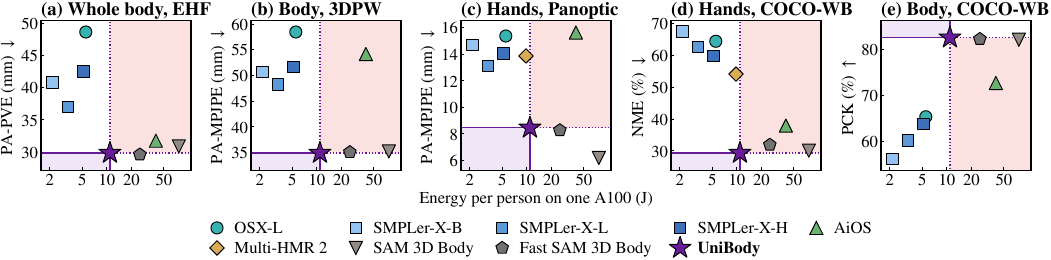}
    \caption{Accuracy against GPU energy per person on one A100 on the same metrics, as
    \cref{fig:supplementary-accuracy-vs-time} does for time. The values are in \cref{tab:supp:methods,tab:supp:energy-methods}.}
    \label{fig:supplementary-accuracy-vs-energy}
\end{figure*}

\section{Expanded energy results}
\label{sec:supp:energy}

\paragraph{Protocol} We query NVML's board-level energy counter across ${\ge}20$\,s of synchronized, back-to-back inferences over the pre-staged inputs and timed region of \cref{tab:efficiency} (capturing board compute, memory, power delivery, and idle power of $83$–$89$\,W on A100 and $113$–$127$\,W on H100/H200, excluding host CPU). Each GPU runs two passes with the models in opposite orders. Savings are computed within each pass, agree within $0.2\times$, and are averaged.

\paragraph{Savings} The values behind \cref{fig:main-energy-person,fig:main-energy-frame} are in \cref{tab:supp:energy}, alongside the matched-crop two-decoder baseline and ViT-H models. At $984$ tokens, dropping the hand decoder and fusion saves $18$–$23\%$ energy on the A100 and $19$–$26\%$ on the H100 and H200; body-only ViT-H saves $2.3\times$ ($1$ person) and $3.1\times$ ($16$ people) on an A100. Across all three GPUs (\cref{tab:supp:energy-gpus}), DINOv3 \ours{} saves $2.2\times$–$2.3\times$ ($1$ person) and ${\sim}3.6\times$ ($64$ people), remaining $2.0\times$–$2.1\times$ ($1$ person) and $3.3\times$–$3.4\times$ ($16$ people) with the shared detector ($1.3$\,J on A100).

\paragraph{Power breakdown and EDP} In \cref{tab:supp:energy-power}, single-person runs stay at or below $57\%$ TDP ($37$–$73\%$ idle energy), giving \ours{} a $2.7\times$–$3.0\times$ dynamic-energy saving above idle. At $64$ people, both compiled models reach $93$–$96\%$ TDP ($13$–$25\%$ clock throttling on H100/H200), equalizing power so energy savings match speedups (eager SAM~3D~Body never exceeds $70\%$ TDP). Overall, \ours{} improves EDP over Fast SAM~3D~Body by $3.6\times$–$4.0\times$ ($1$ person) and ${\sim}13\times$ ($64$ people), and over SAM~3D~Body by $63\times$–$71\times$ and $41\times$–$58\times$.

\paragraph{Other methods} Across all benchmarks and GPUs (\cref{fig:supplementary-accuracy-vs-energy,tab:supp:energy-methods}), no baseline is both lower-energy and more accurate than \ours{}. The cheaper methods (SMPLer-X, OSX-L and Multi-HMR~2) have at least $1.2\times$ \ours{}'s error on every shared metric; SMPLer-X-B/L and OSX-L draw only $100$–$130$\,W. AiOS uses $3.7\times$ \ours{}'s energy and is less accurate. These runs are separate and use other images (\cref{sec:setup}), so their values differ slightly from \cref{tab:supp:energy}.

\begin{table}[t]
  \centering
  \caption{GPU energy on one A100 (80\,GB), the values behind \cref{fig:main-energy-person,fig:main-energy-frame}: energy per image for 1 to 64 people, mean board power for one person, and the saving over Fast SAM~3D~Body on the same backbone for 1 and 16 people. SAM~3D~Body runs as released, all other models compiled in bf16, as in \cref{tab:efficiency}. \emph{Two decoders, our crops}: Fast SAM~3D~Body's two decoders on \ours{}'s 984 tokens (\cref{tab:why}). Lowest energy of each backbone underlined.}
  \label{tab:supp:energy}
  \footnotesize
  \setlength{\tabcolsep}{3pt}
  \begin{adjustbox}{max width=\linewidth}%
  \begin{tabular}{@{}l r cccc c cc@{}}
    \toprule
     & & \multicolumn{4}{c}{\textbf{J per image}} & \textbf{W} & \multicolumn{2}{c}{\textbf{Saving}} \\
    \cmidrule(lr){3-6} \cmidrule(lr){7-7} \cmidrule(l){8-9}
    \textbf{Model} & \textbf{Tokens} & 1 & 4 & 16 & 64 & 1 & 1 & 16 \\
    \midrule
    \multicolumn{9}{@{}l}{\textbf{DINOv3}} \\
    \quad SAM~3D~Body & 3,072 & 73.0 & 153 & 443 & 1,458 & 132 & -- & -- \\
    \quad Fast SAM~3D~Body & 3,072 & 24.1 & 70.7 & 248 & 962 & 227 & -- & -- \\
    \quad Two decoders, our crops & 984 & 13.7 & 30.5 & 90.9 & 328 & 162 & 1.76$\times$ & 2.73$\times$ \\
    \quad \ours{} & 984 & \underline{10.6} & \underline{24.5} & \underline{74.5} & \underline{269} & 176 & 2.27$\times$ & 3.33$\times$ \\
    \multicolumn{9}{@{}l}{\textbf{ViT-H}} \\
    \quad Fast SAM~3D~Body & 2,304 & 16.3 & 42.3 & 143 & 521 & 186 & -- & -- \\
    \quad \ours{}, body only & 768 & \underline{7.0} & \underline{15.5} & \underline{45.8} & \underline{162} & 162 & 2.33$\times$ & 3.12$\times$ \\
    \quad \ours{} & 984 & 8.7 & 19.3 & 58.2 & 207 & 167 & 1.87$\times$ & 2.45$\times$ \\
    \bottomrule
  \end{tabular}
  \end{adjustbox}
\end{table}

\begin{table}[t]
  \centering
  \caption{Energy saving on three GPUs, compiled bf16, for 1 to 64 people per image (compared to Fast SAM~3D~Body), as \cref{tab:supp:gpus} does for speed. Teacher: its energy per image for one person. Each saving is the mean of two runs. ViT-H: \ours{} with the body crop only.}
  \label{tab:supp:energy-gpus}
  \footnotesize
  \setlength{\tabcolsep}{2.5pt}
  \begin{adjustbox}{max width=\linewidth}%
  \begin{tabular}{@{}l ccccc ccccc@{}}
    \toprule
     & \multicolumn{5}{c}{\textbf{DINOv3}} & \multicolumn{5}{c}{\textbf{ViT-H}} \\
    \cmidrule(lr){2-6} \cmidrule(l){7-11}
     & \textbf{Teacher} & \multicolumn{4}{c}{\textbf{Saving}} & \textbf{Teacher} & \multicolumn{4}{c}{\textbf{Saving}} \\
    \cmidrule(lr){3-6} \cmidrule(l){8-11}
    \textbf{GPU} & J & 1 & 4 & 16 & 64 & J & 1 & 4 & 16 & 64 \\
    \midrule
    A100 80\,GB & 24.1 & 2.27 & 2.89 & 3.33 & 3.58 & 16.3 & 2.33 & 2.73 & 3.12 & 3.22 \\
    H100        & 18.1 & 2.21 & 3.13 & 3.41 & 3.64 & 12.8 & 2.14 & 2.98 & 3.12 & 3.26 \\
    H200        & 17.6 & 2.26 & 3.12 & 3.36 & 3.59 & 12.3 & 2.20 & 2.93 & 3.03 & 3.21 \\
    \bottomrule
  \end{tabular}
  \end{adjustbox}
\end{table}

\begin{table*}[t]
  \centering
  \caption{Where the energy goes, for one person and for 64 people per image (DINOv3). W: mean board power. \% limit: that power as a share of the board's limit (400\,W on the A100, 700\,W on the H100 and H200). Idle: the share of the energy the board draws even when idle (idle power times the run's duration). MHz: SM clock at the end of the run (at most 1{,}410 on the A100 and 1{,}980 on the H100 and H200). EDP: each model's energy-delay product (energy times time per image, both from the same measurement) divided by \ours{}'s within each run, then averaged over the two runs.}
  \label{tab:supp:energy-power}
  \small
  \begin{adjustbox}{max width=\textwidth}%
  \begin{tabular}{@{}ll cccc cccc cc@{}}
    \toprule
     & & \multicolumn{4}{c}{\textbf{1 person}} & \multicolumn{4}{c}{\textbf{64 people}} & \multicolumn{2}{c}{\textbf{EDP / \ours{}}} \\
    \cmidrule(lr){3-6} \cmidrule(lr){7-10} \cmidrule(l){11-12}
    \textbf{GPU} & \textbf{Model} & W & \% limit & idle & MHz & W & \% limit & idle & MHz & 1 & 64 \\
    \midrule
    A100 & SAM~3D~Body & 132 & 33 & 63\% & 1{,}342 & 280 & 70 & 30\% & 1{,}410 & 63.2$\times$ & 40.8$\times$ \\
     & Fast SAM~3D~Body & 227 & 57 & 37\% & 1{,}410 & 378 & 95 & 22\% & 1{,}410 & 4.0$\times$ & 13.0$\times$ \\
     & \ours{} & 176 & 44 & 47\% & 1{,}410 & 385 & 96 & 22\% & 1{,}358 & 1.0$\times$ & 1.0$\times$ \\
    \midrule
    H100 & SAM~3D~Body & 168 & 24 & 73\% & 1{,}980 & 418 & 60 & 29\% & 1{,}965 & 68.3$\times$ & 57.5$\times$ \\
     & Fast SAM~3D~Body & 289 & 41 & 42\% & 1{,}980 & 654 & 93 & 19\% & 1{,}628 & 3.6$\times$ & 13.6$\times$ \\
     & \ours{} & 214 & 31 & 57\% & 1{,}980 & 670 & 96 & 18\% & 1{,}725 & 1.0$\times$ & 1.0$\times$ \\
    \midrule
    H200 & SAM~3D~Body & 159 & 23 & 73\% & 1{,}980 & 418 & 60 & 28\% & 1{,}965 & 71.2$\times$ & 53.8$\times$ \\
     & Fast SAM~3D~Body & 281 & 40 & 41\% & 1{,}980 & 658 & 94 & 18\% & 1{,}492 & 3.7$\times$ & 13.1$\times$ \\
     & \ours{} & 206 & 29 & 56\% & 1{,}980 & 670 & 96 & 17\% & 1{,}680 & 1.0$\times$ & 1.0$\times$ \\
    \bottomrule
  \end{tabular}
  \end{adjustbox}
\end{table*}

\begin{table}[t]
  \centering
  \caption{GPU energy per person of every method as released, for one person, with the protocol of \cref{tab:supp:methods}, in runs separate from \cref{tab:supp:energy}. W: mean board power on the A100. $\times$\ours{}: energy relative to \ours{} on the A100. Lowest energy per person on each GPU underlined. Accuracy of each method in \cref{tab:supp:methods}. AiOS and Multi-HMR~2 find the people in the whole image themselves; the others receive a person box.}
  \label{tab:supp:energy-methods}
  \footnotesize
  \setlength{\tabcolsep}{3pt}
  \begin{adjustbox}{max width=\linewidth}%
  \begin{tabular}{@{}l ccc cc@{}}
    \toprule
     & \multicolumn{3}{c}{\textbf{J per person}} & \multicolumn{2}{c}{\textbf{A100}} \\
    \cmidrule(lr){2-4} \cmidrule(l){5-6}
    \textbf{Method} & A100 & H100 & H200 & W & $\times$\ours{} \\
    \midrule
    OSX-L & 5.5 & 5.4 & 5.5 & 103 & 0.51 \\
    SMPLer-X-B & \underline{2.2} & \underline{2.1} & \underline{2.1} & 100 & 0.20 \\
    SMPLer-X-L & 3.3 & 3.0 & 3.0 & 130 & 0.31 \\
    SMPLer-X-H & 5.2 & 3.9 & 3.8 & 182 & 0.48 \\
    AiOS & 39.9 & 36.8 & 36.2 & 115 & 3.66 \\
    Multi-HMR~2 & 9.8 & 6.8 & 6.6 & 190 & 0.89 \\
    SAM~3D~Body & 76.2 & 59.2 & 57.5 & 155 & 6.99 \\
    Fast SAM~3D~Body & 25.4 & 17.9 & 17.9 & 250 & 2.33 \\
    \ours{} & 10.9 & 7.8 & 8.0 & 192 & 1.00 \\
    \bottomrule
  \end{tabular}
  \end{adjustbox}
\end{table}

\section{Expanded qualitative results}
\label{supp:qualitative}

People drawn at random (so that no method is favored) complement the selected examples of the main paper in \cref{fig:suppl-qual-random-hands,fig:suppl-qual-random-body}. On hands, SAM~3D~Body, Fast SAM~3D~Body or UniBody is the most accurate on 6 of the 8 people, and AiOS on the other two. UniBody's hand error is within 2.1 points of its teacher's on 7 people, and on the 8$^\text{th}$, we observe an outlier (24.2\% for UniBody against its teacher's 14.9\%). On bodies, \ours{} is within $0.4$ points of its teacher for all 8 people and has the lowest or joint-lowest error for 5 of them, at $58$\,ms per person against $106$\,ms for its teacher and $490$\,ms for SAM~3D~Body.

\begin{figure*}[t]
    \centering
    \includegraphics[width=\linewidth]{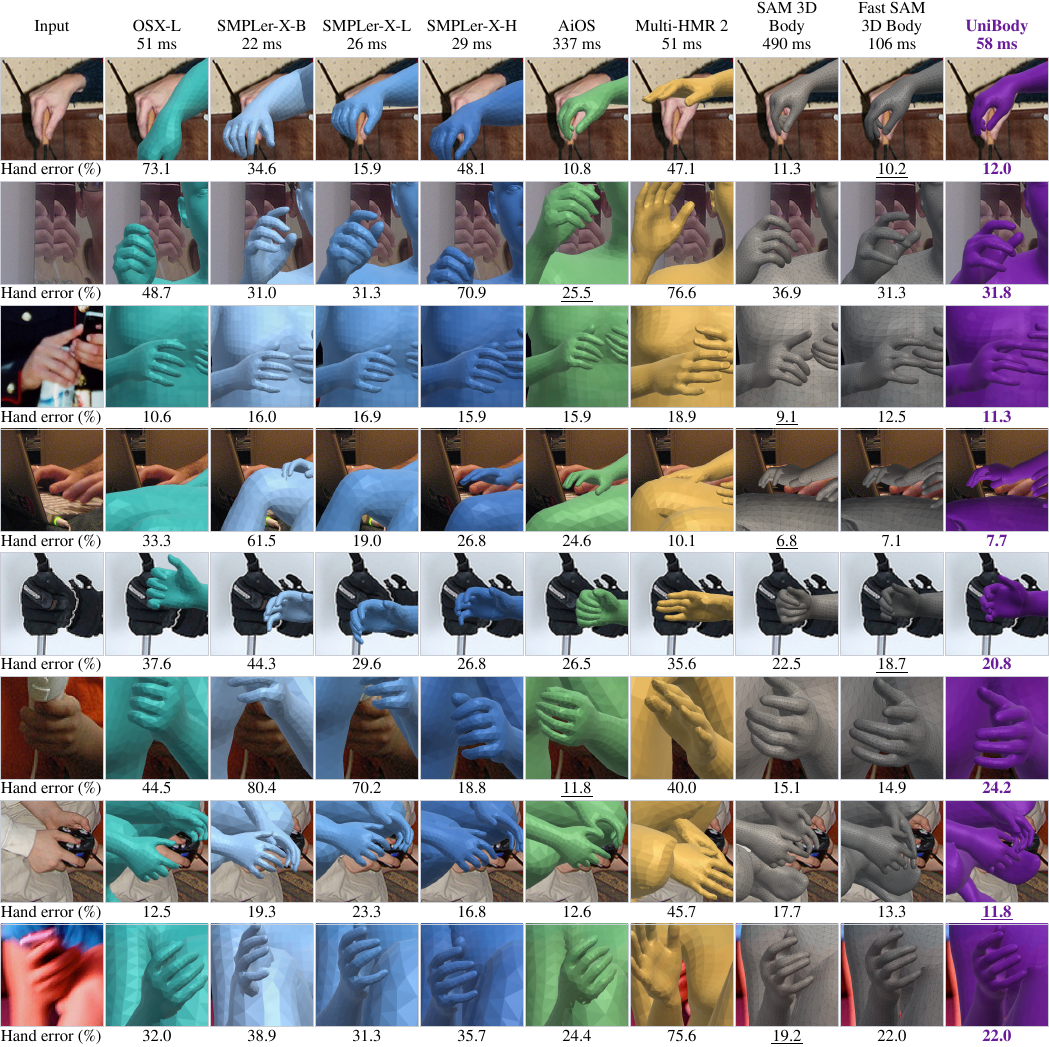}
    \caption{Hands of 8 people drawn at random (uniformly, with a fixed seed) from the 300 people of \cref{fig:qual-hands}, one hand each. This follows the same definitions as \cref{fig:qual-hands}.}
    \label{fig:suppl-qual-random-hands}
\end{figure*}

\begin{figure*}[t]
    \centering
    \includegraphics[width=0.94\linewidth]{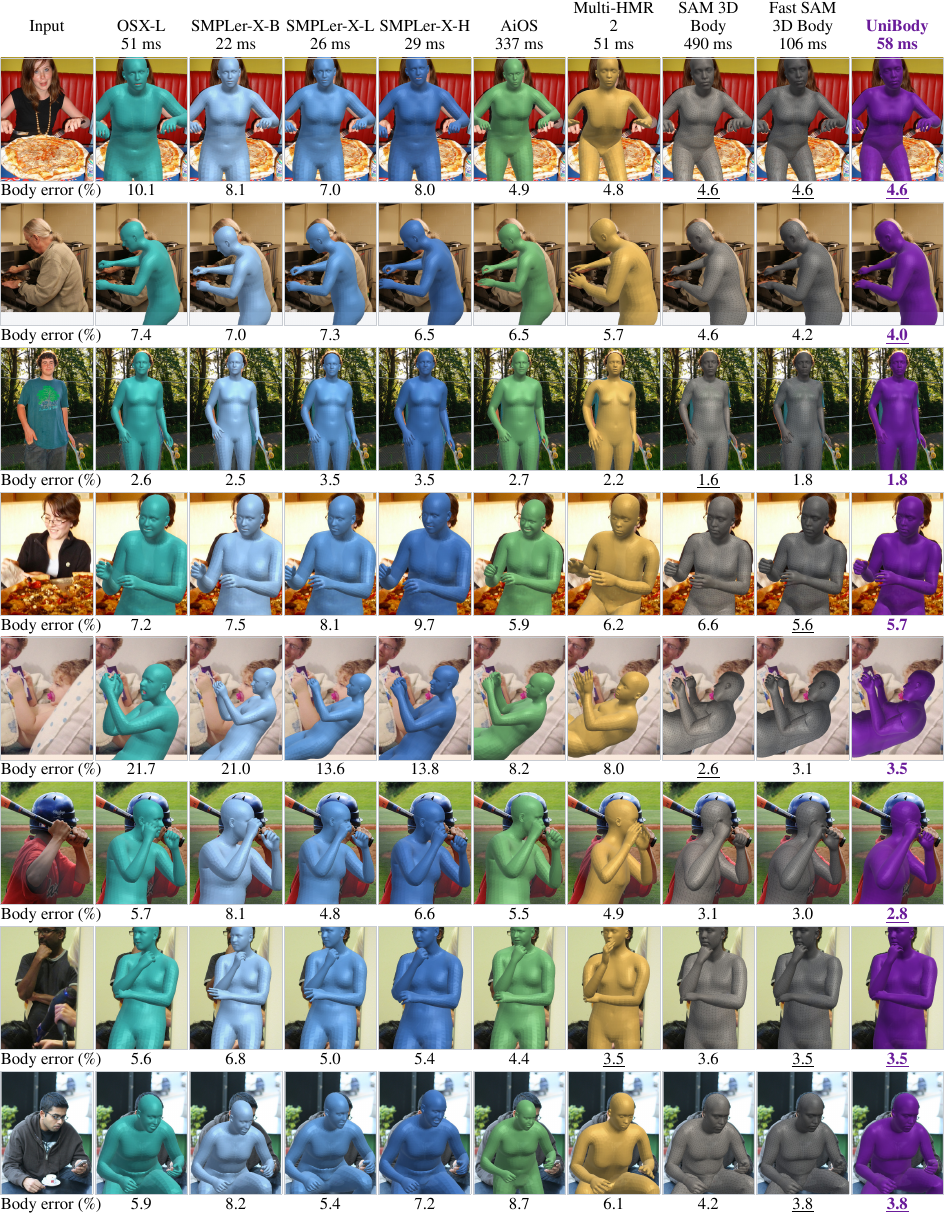}
    \caption{Bodies of 8 people drawn at random (uniformly, with a fixed seed) from the 300 people of \cref{fig:qual-hands}. Number under each panel is the body error: the mean 2D distance over the annotated body keypoints from shoulders to ankles, as a percentage of the person-box size. Times as in \cref{fig:qual-hands}. Multi-HMR~2 predicts a different body model, so its body error is approximate.}
    \label{fig:suppl-qual-random-body}
\end{figure*}

\section{One decoder against two}
\label{sec:supp:why}

We compare \ours{} with cheaper versions of the two-decoder pipeline on DINOv3 in \cref{tab:why}. Without training, the pipeline is worse than the teacher on 8 to 12 of the 17 metrics, whether given \ours{}'s crops, its own published $384$\,px setting or token merging. Fine-tuned with \ours{}'s data, recipe and number of steps, it still fails 4 to 6 metrics across two seeds, a higher learning rate and larger hand crops, and all runs fail the same 4: EHF PVE, EMDB MPJPE and PVE, and Panoptic's wrist-aligned hand error. \ours{}, trained identically, fails none (one with the pipeline's plain bilinear crops), and at the same 984 tokens it is also faster, since it runs one decoder and no fusion.

\begin{table*}[t]
  \centering
  \caption{Ablating single-decoder consolidation against reduced-compute two-decoder baselines (DINOv3). Fast SAM~3D~Body variants with reduced tokens or FLOPs are compared before and after fine-tuning with \ours{}'s data, training protocol, and step count. \emph{Worse} follows \cref{tab:main} across the $17$ shared metrics (excluding full 3DPW); $\Delta$EHF and $\Delta$EMDB report error increases (mm) relative to the teacher on EHF PA-PVE and EMDB MPJPE. Speedups over the teacher are benchmarked on an A100 for $1$, $4$, and $16$ people per image (token merging reduces FLOPs only and is untimed). \emph{Plain bilinear crops} isolates the decoder architecture by applying the teacher's crop sampling to \ours{}. Best results are underlined.}
  \label{tab:why}
  \small
  \begin{tabular*}{\textwidth}{@{\extracolsep{\fill}}l r c c c ccc@{}}
    \toprule
     & & & & & \multicolumn{3}{c}{\textbf{Speedup}} \\
    \cmidrule(l){6-8}
    \textbf{Model} & \textbf{Tokens} & \textbf{Worse (of 17)} & \textbf{$\Delta$EHF} $\downarrow$ & \textbf{$\Delta$EMDB} $\downarrow$ & \textbf{1} & \textbf{4} & \textbf{16} \\
    \midrule
    Fast SAM~3D~Body (teacher), $512 + 2{\times}512$ & 3,072 & -- & -- & -- & 1.00 & 1.00 & 1.00 \\
    \midrule
    \multicolumn{8}{@{}l}{\textbf{Two decoders, cheaper input, no training}} \\
    \quad published setting, $384 + 2{\times}384$ & 1,728 & 8 & 3.36 & 2.27 & 1.23 & 1.42 & 1.67 \\
    \quad token merging (56\% of encoder FLOPs) & 3,072 & 12 & 1.88 & 1.98 & -- & -- & -- \\
    \quad our crops, $448 + 2{\times}160$ & 984 & 11 & 2.46 & 0.76 & 1.25 & 1.77 & 2.47 \\
    \midrule
    \multicolumn{8}{@{}l}{\textbf{Two decoders, fine-tuned like \ours{}}} \\
    \quad our crops, $448 + 2{\times}160$ & 984 & 5 & 1.05 & 1.53 & 1.25 & 1.77 & 2.47 \\
    \quad\quad second seed & 984 & 5 & 1.16 & 1.34 & 1.25 & 1.77 & 2.47 \\
    \quad\quad higher learning rate & 984 & 6 & 1.44 & 1.05 & 1.25 & 1.77 & 2.47 \\
    \quad larger hand crops, $448 + 2{\times}224$ & 1,176 & 4 & 0.91 & 1.34 & 1.19 & 1.63 & 2.16 \\
    \midrule
    \multicolumn{8}{@{}l}{\textbf{One decoder (\ours{})}} \\
    \quad plain bilinear crops & 984 & 1 & 0.54 & 1.00 & \underline{1.77} & \underline{2.39} & \underline{3.12} \\
    \quad area-averaged crops (ours) & 984 & \underline{0} & \underline{0.25} & \underline{0.65} & \underline{1.77} & \underline{2.39} & \underline{3.12} \\
    \bottomrule
  \end{tabular*}
\end{table*}

\section{Further ablations}
\label{sec:supp:ablations}

The additional ablations of \cref{tab:supp:ablations} cover the training data, the crop sampling, and the ViT-H crops. Training on COCO \texttt{train2017} alone changes no metric in the table by more than $0.18$ and still matches the teacher on all 17. With the pipeline's plain bilinear crops, the jitter improvement disappears on DINOv3 ($+1.00\text{\,m/s}^2$, back to the teacher's level) and shrinks on ViT-H ($+0.74\text{\,m/s}^2$). On ViT-H, every variant with a $448$\,px body crop misses EMDB MPJPE by more than the margin ($+1.3$ to $+1.5$\,mm against the teacher), which is why \ours{} keeps the native $512$\,px body crop on this backbone. Among these variants, windowed position embeddings give the hand crops better 3D hand accuracy than resampled ones (EHF hands $-0.03$ against $+0.37$\,mm, Panoptic hand $-0.30$ against $+0.07$\,mm).

\begin{table*}[t]
  \centering
  \caption{Further ablations, as in \cref{tab:ablations}: differences to \ours{} on the same backbone (DINOv3: $448 + 2{\times}160$; ViT-H: $512$ body only) in the units of \cref{tab:main}, signed so that positive is worse; 3DPW on its 297-frame subset. $^*$ means the paired 95\% interval excludes zero. ``Worse'' counts the metrics, out of 17, on which a model is worse than its teacher by more than the margin. Speedup over the teacher on an A100 for 1, 4 and 16 people per image. Position embeddings of the ViT-H hand crops: the whole learned grid resampled, or its centered window (\cref{sec:method}). Best change of each backbone underlined.}
  \label{tab:supp:ablations}
  \small
  \begin{adjustbox}{max width=\textwidth}%
  \begin{tabular}{@{}l r cc c cc c cc c ccc@{}}
    \toprule
     & & \multicolumn{2}{c}{\textbf{EHF}} & \textbf{3DPW} & \multicolumn{2}{c}{\textbf{EMDB}} & \textbf{Panoptic} & \multicolumn{2}{c}{\textbf{COCO-WB}} & & \multicolumn{3}{c}{\textbf{Speedup}} \\
    \cmidrule(lr){3-4} \cmidrule(lr){5-5} \cmidrule(lr){6-7} \cmidrule(lr){8-8} \cmidrule(lr){9-10} \cmidrule(l){12-14}
    \textbf{Change} & \textbf{Tokens} & all & hands & PA & MPJPE & accel. & hand & hand & body & \textbf{Worse (of 17)} & 1 & 4 & 16 \\
    \midrule
    \multicolumn{14}{@{}l}{\textbf{DINOv3}} \\
    \quad \ours{}, $448 + 2{\times}160$ (reference) & 984 & -- & -- & -- & -- & -- & -- & -- & -- & 0 & 1.77 & 2.39 & 3.12 \\
    \quad COCO \texttt{train2017} only & 984 & $\underline{+0.12^*}$ & $0.00$ & $\underline{+0.05^*}$ & $\underline{+0.02}$ & $\underline{+0.10}$ & $+0.03^*$ & $\underline{-0.18^*}$ & $-0.04$ & \underline{0} & \underline{1.77} & \underline{2.39} & \underline{3.12} \\
    \quad plain bilinear crops & 984 & $+0.29^*$ & $\underline{-0.08^*}$ & $+0.09^*$ & $+0.36^*$ & $+1.00^*$ & $\underline{-0.07^*}$ & $-0.03$ & $\underline{-0.10}$ & 1 & \underline{1.77} & \underline{2.39} & \underline{3.12} \\
    \midrule
    \multicolumn{14}{@{}l}{\textbf{ViT-H}} \\
    \quad \ours{}, $512$ body only (reference) & 768 & -- & -- & -- & -- & -- & -- & -- & -- & 0 & 2.00 & 2.32 & 3.03 \\
    \quad plain bilinear crops & 768 & $\underline{-0.07}$ & $\underline{-0.08^*}$ & $\underline{-0.17^*}$ & $\underline{-0.39^*}$ & $\underline{+0.74^*}$ & $-0.01^*$ & $\underline{+0.06}$ & $-0.01$ & \underline{0} & 2.00 & 2.32 & 3.03 \\
    \quad body crop $448$\,px, no hand crops & 588 & $+0.46$ & $+0.26^*$ & $+0.18$ & $+0.70^*$ & $+1.00^*$ & $-0.01$ & $+0.19$ & $-0.07$ & 1 & \underline{2.09} & \underline{2.73} & \underline{3.75} \\
    \quad $448 + 2{\times}192$, resampled position embeddings & 804 & $+0.64^*$ & $+0.37^*$ & $+0.18$ & $+0.86^*$ & $+0.93^*$ & $+0.07^*$ & $+0.21$ & $-0.13$ & 1 & 1.69 & 2.18 & 2.78 \\
    \quad $448 + 2{\times}192$, windowed position embeddings & 804 & $+0.86^*$ & $-0.03$ & $+0.13$ & $+0.86^*$ & $+0.93^*$ & $\underline{-0.30^*}$ & $+0.20$ & $\underline{-0.20}$ & 1 & 1.66 & 2.20 & 2.79 \\
    \bottomrule
  \end{tabular}
  \end{adjustbox}
\end{table*}

\fi

\end{document}